\documentclass[letterpaper]{article}
\usepackage[preprint]{aaai2027}
\usepackage[hyphens]{url}
\usepackage{graphicx}
\usepackage{natbib}
\usepackage{caption}
\usepackage{amsmath,amsfonts,amssymb}
\usepackage{algorithm}
\usepackage{algorithmic}
\usepackage{booktabs}
\usepackage{array}
\usepackage{textcomp}
\usepackage{xcolor}
\usepackage{multirow}
\usepackage{makecell}
\usepackage{diagbox}
\providecommand{\Description}[1]{}
\newtheorem{theorem}{Theorem}
\newtheorem{lemma}{Lemma}
\newtheorem{proposition}{Proposition}

\newtheorem{definition}{Definition}

\title{{Aligning LLMs with Strategic Human Feedback:\\ Truthful Aggregation without Monetary Incentives}}
\author{{Shugang Hao\textsuperscript{\rm 1}, Lingjie Duan\textsuperscript{\rm 2}\corresponding}}
\affiliations{{%
\textsuperscript{\rm 1}SUTD Wireless Innovation Centre, Singapore University of Technology and Design, Singapore 487372\\
\textsuperscript{\rm 2}Internet of Things Thrust and Artificial Intelligence Thrust,\\
Hong Kong University of Science and Technology (Guangzhou), Guangzhou 511455, China\\
shugang\_hao@alumni.sutd.edu.sg, lingjieduan@hkust-gz.edu.cn}}
\newtheorem{innerscor}{Corollary}
\newenvironment{scorollary}[1]{\renewcommand\theinnerscor{#1}\innerscor}{\endinnerscor}
\newtheorem{innersprop}{Proposition}
\newenvironment{sproposition}[1]{\renewcommand\theinnersprop{#1}\innersprop}{\endinnersprop}
\newtheorem{innerslem}{Lemma}
\newenvironment{slemma}[1]{\renewcommand\theinnerslem{#1}\innerslem}{\endinnerslem}
\newtheorem{innersdef}{Definition}
\newenvironment{sdefinition}[1]{\renewcommand\theinnersdef{#1}\innersdef}{\endinnersdef}
\begin{document}
\maketitle
\pagestyle{plain}
\thispagestyle{plain}
\begin{abstract}
To better serve users' demands, it is crucial to tightly align LLM-generated content with user preferences. Modern LLM systems (e.g., ChatGPT and Gemini) crowdsource preference feedback from massive users through unpaid channels, where hundreds of strategic votes suffice to shift model rankings. Existing works rely on monetary payment to incentivize truthful feedback, which is structurally unavailable with no payment channel to voluntary labelers. In this paper, we study how to truthfully aggregate human preferences from strategic labelers without monetary incentives. We prove that both the current averaging practice of LLM alignment and the truthful weighted median can incur a large alignment loss. We design a PArtial Information Disclosure (PAID) mechanism to ensure labelers' truthful feedback and minimize the system's alignment loss. We prove that PAID's alignment loss is at most 1/4 of the averaging practice, {4/7 of committed averaging in Bayesian equilibrium,} and 5/11 of the weighted median, and asymptotically exactly 1/4 of {all three}.  We also show PAID is robust to the system's inaccurate human belief {and to random or malicious feedback}. {LLM fine-tuning experiments on three real-world preference datasets demonstrate that PAID outperforms state-of-the-art preference-optimization methods across three model scales and labeler numbers, with an average win rate of 67.1\% against SimPO, SimPER, and D2PO.}
\end{abstract}

\begin{links}
\link{Code}{https://github.com/shuganghao/PAID}
\end{links}

\section{Introduction}

 Large Language Models (LLMs) have succeeded in a wide range of tasks such as text and video generation (e.g., ChatGPT and Veo). To better serve users' demands, it is crucial to tightly align LLM-generated content with user preferences (e.g., \citealp{tie2025survey}). Reinforcement learning from human feedback (RLHF) has become the standard approach to this preference alignment problem (e.g., \citealp{ouyang2022training,lambert2025rlhf}). It trains the policy on a human-annotated preference dataset,  through a learned reward model or direct preference optimization (e.g., \citealp{rafailov2024direct}).

However, recent studies (e.g., \citealp{sun2024mechanism,soumalias2024truthful,park2024rlhf,duetting2024mechanism}) find that labelers may disagree on the LLM’s outputs and misreport their feedback to influence the system's alignment towards their preferences. For example, a labeler with preference 3 for a response, suspecting the other two labelers prefer it at 6, may strategically feedback 0 to drag the final average evaluation from 5 down to 4, closer to his own 3 \cite{conitzer2024social}. {Experiments further find that 27\% of participants strategically misreport their preferences in collective-choice surveys \cite{meginnis2021strategic}, and that votes deviate from voters' ideal points by 20.28 under the averaging aggregation versus 12.54 under the median one \cite{louis2023trimming}.} In deployed leaderboards such as Chatbot Arena, hundreds to a thousand strategic votes cast against true preferences further suffice to promote or demote a target model \cite{huang2025leaderboard,min2025rigging}, posing a significant risk to the correctness and fairness of the system's alignment (e.g., \citealp{zheng2024judging,wu2023style,chen2024humans,entezami2025misalignment}).

Recent LLM studies design mechanisms to aggregate multiple labelers' diverse preferences while assuming truthful reports (e.g., \citealp{xue2023reinforcement,chakraborty2024maxmin,dong2023aligndiff,liu2025statistical,kim2026beyond,halpern2025pairwise}). Another line ensures truthful preferences through payment-based designs (e.g., \citealp{sun2024mechanism,soumalias2024truthful,dubey2024auctions,liu2025humans}). Related studies on collective revelation (e.g., \citealp{goel2009collective}), strategic machine learning (e.g., \citealp{tu2022incentive}), peer prediction (e.g., \citealp{kong2018eliciting,wu2024eliciting}), proper scoring rules (e.g., \citealp{tyralis2024review}), prediction markets (e.g., \citealp{karimi2022put}), {and contract-based information revelation (e.g., \citealp{lai2021learning})} likewise rely on monetary incentives. In practice, monetary mechanisms involve complicated billing and become prohibitively expensive for a large pool of human feedback (e.g., \citealp{ipeirotis2010quality}). {More fundamentally, deployed LLM systems (e.g., ChatGPT, Gemini, and Claude) collect preferences through unpaid channels with no payment channel to massive voluntary labelers, making monetary elicitation structurally unavailable and necessitating non-monetary truthful mechanism design.}

{Prior online aggregation mechanisms (\citealp{hao2025online,hao2026truthful}) dynamically adjust labelers' weights based on feedback accuracy.} Aggregating labelers' actual preferences is challenging, as the system cannot verify or correct misreports (e.g., \citealp{sun2024mechanism}) while labelers strategically manipulate their feedback against its inference. The current practice of LLM alignment averages strategic labelers' preference feedback (e.g., RLHF \citealp{ouyang2022training}, \citealp{rafailov2024direct}, \citealp{song2024preference}), neglecting their strategic manipulation for their own benefit. Our first question arises:
\begin{itemize}
    \item \textit{Q1. How bad is the current practice of LLM alignment facing strategic human feedback?}
\end{itemize}

Later we prove that the current practice of LLM alignment performs poorly, motivating other truthful mechanisms from two streams of non-monetary/indirect work. On one hand, conventional wisdom studies cheap-talk games \cite{crawford1982strategic}, where information senders (i.e., labelers) observe the nature state and send messages to affect the receiver's (system's) inference (e.g., \citealp{hao2024save}, \citealp{lu2023adversarial}, \citealp{arieli2023mediated}). A related line on optimal delegation also derives interval decision rules (e.g., \citealp{holmstrom1984delegation,melumad1991communication,alonso2008optimal}). Yet, these mechanisms consider either one or two information senders and assume uniformity in their preferences, which cannot fit our scenario with an arbitrary labeler number and diverse preferences.

On the other hand, the algorithmic game theory literature studies facility location games (e.g., \citealp{asadi2022collaborative,chen2024mechanism,li2024strategyproof}), where customers strategically misreport locations to mislead the facility placement. The popular ``weighted median'' scheme (e.g., \citealp{conitzer2024social,wang2024positive}) is widely used there as a non-monetary truthful mechanism. \citet{buening2025strategyproof} similarly resort to a median-of-MLEs estimator for approximately strategyproof RLHF at an inherent multiplicative loss. Yet, later we prove that this truthful median scheme can still incur a large alignment loss. Our second question is thus:
\begin{itemize}
    \item \textit{Q2. How to design truthful mechanisms to aggregate human feedback from strategic labelers and reduce the system's alignment loss as much as possible?}
\end{itemize}

We summarize our key novelty and main results below.
\begin{itemize}
    \item \textit{Aligning LLMs with Strategic Human Feedback:} In this work, we focus on how to truthfully aggregate crowdsourced human preference from strategic labelers in LLM alignment. Unlike the monetary mechanisms in the LLM literature (e.g., \citealp{sun2024mechanism,soumalias2024truthful,park2024rlhf,dubey2024auctions}), we study non-monetary mechanism design to guide \textit{how an LLM system can best aggregate strategic human feedback for a fair alignment}.

    \item \textit{A novel truthful partial information disclosure mechanism:}
We prove that the popular weighted median scheme, though truthful, can perform no better than the current LLM alignment practice. We thus design a novel PArtial Information Disclosure (PAID) mechanism that asks each labeler to feedback a range instead of a point, with a closed-form design for uniform preferences.
We prove that our PAID's error is at most 1/4 of the LLM alignment practice and 5/11 of the weighted median, and asymptotically exactly 1/4 of both. {Even if the system commits to averaging the strategic reports, whose Bayesian equilibrium retains more information, our PAID's error is at most 4/7 of it and asymptotically 1/4 under uniform preferences.}

    \item \textit{Robustness to labelers' general preference distributions and the system's inaccurate human belief:}
    We propose an efficient algorithm for general preference
distributions and further establish its local quadratic
convergence under truncated normal preferences. We  prove that our PAID well bounds the alignment loss under inaccurate human belief {and random or malicious feedback}. {LLM fine-tuning experiments on three real-world preference datasets demonstrate that our PAID outperforms state-of-the-art preference-optimization methods across three model scales and labeler numbers, with an average win rate of 67.1\% against SimPO, SimPER, and D2PO.}
\end{itemize}

\section{System Model and Problem Formulation}\label{S2}

In this section, we first introduce our system model, then formulate the dynamic Bayesian game with desired properties, and finally analyze two benchmark schemes in the literature.

\subsection{System Model of LLM Alignment}\label{S2.1}

\begin{figure}[t]
    \centering
    \includegraphics[width=0.93\linewidth]{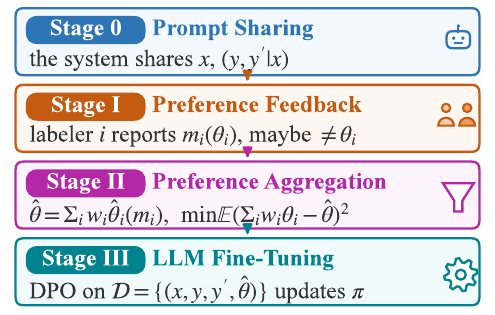}
    \Description{Diagram of the four stages: the system shares a prompt and two responses, strategic labelers feed back possibly manipulated preferences, the system aggregates them, and the aggregated preferences fine-tune the LLM.}
    \caption{System model of LLM preference aggregation in four stages: the system shares prompts and paired responses (Stage 0), $N$ strategic labelers feedback possibly manipulated preferences (Stage I), and the system truthfully aggregates them (Stage II) to fine-tune the LLM (Stage III).}
    \label{fig-model}
\end{figure}

As shown in Figure~\ref{fig-model}, we consider an LLM alignment process to aggregate preference feedback from $N$$\geq$$2$ strategic human labelers (e.g., \citealp{park2024rlhf,ouyang2022training,sun2024mechanism}). We detail the four stages below.

\textit{Stage 0 (Prompt Sharing).} The system draws a prompt $x$ from the context space $\mathcal{X}$, generates pairwise responses $(y, y'|x)$ from the response space $\mathcal{Y}$, and shares both with $N$ labelers for their preference feedback.

\textit{Stage I (Preference Feedback).} After receiving $(y, y'|x)$ from the system, each strategic labeler $i$$\in$$[N]$:=$\{1,\cdots,N\}$ independently realizes his continuous private preference $\theta_{i} = p_i(y \succ y'|x)$ as the probability
of preferring response $y$ over $y'$ for prompt $x$, which is within a bounded interval $[A_i, B_i] \subseteq [0, 1]$. {Modeling preferences as latent continuous probabilities is standard, as the Bradley-Terry model behind reward modeling and DPO defines each labeler's preference exactly as such a probability of preferring one response over the other (e.g., \citealp{stiennon2020learning,rafailov2024direct,zeng2024token,soumalias2024truthful}). Richer feedback formats also reduce to this pairwise unit. For example, a ranking over $K$ responses decomposes into pairwise comparisons, and scalar ratings induce pairwise preferences through score comparison. The Nectar and UltraFeedback datasets in our case study are constructed exactly in these two ways  \cite{zhu2024starling,cui2024ultrafeedback}.}

Expecting the system to adopt his preference as the final one, he may feedback another $m_{i}(\theta_{i})$ different from his actual $\theta_{i}$ to the system. The system and the other labelers have no access to his private preference and are uncertain of his $\theta_i$ realization. Instead, they can only infer from his historical feedback that $\theta_i$ in the range of $[A_i, B_i]$ is roughly distributed according to a PDF $f_i(\cdot)$ with mean $\mu_i$ and variance $\sigma_i^2$. This common-prior assumption is standard in mechanism design for preference elicitation (e.g., \citealp{sun2024mechanism,soumalias2024truthful}). It is also feasible in practice, as deployed systems log each labeler's long feedback history over many prompts and routinely fit per-labeler rating distributions from such logs for quality control (e.g., \citealp{ouyang2022training,ipeirotis2010quality}). Later in the extension section, we extend our mechanism and design to address the case where the system holds even inaccurate inference or belief of each labeler $i$'s $\theta_i$ distribution.

\textit{Stage II (Preference Aggregation).} According to $N$ labelers' feedback $\{m_i(\theta_i)\}_{i=1}^N$, the system determines a final preference $\hat{\theta}(\{m_i(\theta_i)\}_{i=1}^N)$ to approximate the weighted-average  $\sum_{i=1}^N w_i\theta_i$, where labeler $i$'s weight $w_i$ ($\sum_{i=1}^N w_i$=1, with $w_i$=$\frac{1}{N}$ a special case) reflects his past feedback accuracy (e.g., \citealp{conitzer2024social,zhu2024decoding}) {or the population share of the user group he represents, with higher weights for minority groups if desired}. The system repeats over distinct prompts and responses.

\textit{Stage III (LLM Fine-Tuning).} Each aggregated preference $\hat{\theta}$ is included to construct the human preference dataset $\mathcal{D}$. Based on $\mathcal{D}$, the system then learns a policy $\pi$ using direct preference optimization (DPO) to solve a KL-regularized optimization problem against the reference policy $\pi_{\text{ref}}$ (e.g., \citealp{rafailov2024direct}):
\begin{align*}
        \min_{\pi} -\mathbb{E}_{(x, y, y')\sim \mathcal{D}}  \ln \sigma\bigg(
 \beta \ln \frac{\pi(y|x)}{\pi_{\text{ref}}(y|x)} - \beta \ln \frac{\pi(y'|x)}{\pi_{\text{ref}}(y'|x)}\bigg),
    \end{align*}
where $\sigma(\cdot)$ is the logistic function and $\beta$ evaluates the deviation from $\pi_{\text{ref}}$. The fine-tuning performance thus highly relates to the quality of the collected human preference dataset $\mathcal{D}$, as manipulated feedback corrupts the aggregated $\hat{\theta}$ and misleads the learned policy $\pi$. Later, our case study validates via end-to-end fine-tuning experiments that more accurate truthful aggregation yields better aligned models.

Each strategic labeler $i$ is uncertain about the others' preferences $\theta_{-i}$ and their feedback strategies $m_{-i}(\cdot)$ from their $\theta_{-i}$.
We define his loss function $\ell_i$ as the mean square error (MSE) as follows (e.g., \citealp{jaeger2023invitation}): 
\begin{align}\label{e2}
   &\ell_i(\theta_i, \hat{\theta}(\{m_j(\theta_j)\}_{j=1}^N)) \nonumber \\
   = & \mathbb{E}_{\theta_{-i}, m_{-i}(\theta_{-i})}
    \big(\theta_i- \hat{\theta}(\{m_j(\theta_j)\}_{j=1}^N)\big)^2.
\end{align}

Not favoring any labeler, the system targets the weighted preference $\sum_{i=1}^N w_i \theta_i$, minimizing the MSE between it and its final alignment $\hat{\theta}(\{m_i(\theta_i)\}_{i=1}^N)$:
\begin{align}\label{e5}
&L\big(\hat{\theta}(\{m_i(\theta_i)\}_{i=1}^N)\big) \\
    =&\mathbb{E}_{\{\theta_i\}_{i=1}^N, \{m_i(\theta_i)\}_{i=1}^N  }
\bigg(\sum_{i=1}^N w_i\theta_i - \hat{\theta}(\{m_i(\theta_i)\}_{i=1}^N)\bigg)^2.  \nonumber
\end{align}

\subsection{Dynamic Bayesian Game Formulation}\label{S2.2}

We now formulate a dynamic Bayesian game with two decisions under incomplete information:\footnote{There is no strategic decision for human feedback or system evaluation in Stages 0 and III.}
\begin{itemize}
    \item \textit{Labeler side (Stage I)}. Each labeler $i$ decides his feedback $m_i(\theta_i)$ to minimize his loss in \eqref{e2}.

    \item \textit{System side (Stage II)}. The system decides its inference for final alignment $\hat{\theta}$ to minimize its alignment loss in \eqref{e5}.
\end{itemize}

Note that the system cannot verify if a strategic labeler's feedback is true ($m_i(\theta_i)$=$\theta_i$) or not. Further, labelers are strategic in manipulating their feedback against the system's inference for their own loss minimization, which makes it even harder to learn their preferences. For example, labeler $i$ expecting $\theta_i$$<$$\hat{\theta}(\{m_i(\theta_i)\}_{i=1}^N)$ will under-report his preference $m_i(\theta_i)$$<$$\theta_i$ to mislead the final $\hat{\theta}$ closer to $\theta_i$.

To handle the two challenges, our information disclosure mechanism should satisfy two desired properties below:
\begin{itemize}
    \item \textit{Truthfulness}. A mechanism is truthful if each labeler $i$ chooses the feedback $m_i(\theta_i)$ from his feedback space $\bar{M}_i$ that most accurately reveals his preference $\theta_i$.

    \item \textit{Efficiency}. A mechanism is efficient if it reduces the system's alignment loss in \eqref{e5} as much as possible.
\end{itemize}

\subsection{Benchmark Aggregation Schemes}\label{S3}

We first analyze two benchmark schemes in the literature against the two desired properties above.

\textit{Benchmark 1: Current Practice of LLM Alignment.}
{To our best knowledge,} the current practice of LLM alignment (e.g.,  \citealp{ouyang2022training}, \citealp{rafailov2024direct}, \citealp{song2024preference}) is to take an average of strategic labelers' preference feedback, ignoring their strategic manipulation for their own benefit. As a result, each strategic labeler reports an arbitrary preference instead of the ground truth, which is so-called cheap talk (e.g., \citealp{antic2023equilibrium,smirnov2024designing}). Thus, the best the system can do is to blindly minimize its alignment loss in \eqref{e5} over $\{\theta_i\}_{i=1}^N$ distributions as $\min_{\hat{\theta}} \mathbb{E}_{\{\theta_i\}_{i=1}^N}\big(\sum_{i=1}^N w_i \theta_i - \hat{\theta}\big)^2$, which is convex in $\hat{\theta}$.

Solving its first-order condition and substituting into \eqref{e5} gives the system's alignment loss below.

\begin{lemma}\label{lemma-bm-1}
    Under benchmark 1, the LLM system determines the final evaluation $\hat{\theta}$ as a weighted sum of the mean $\mu_i$ of each labeler $i$'s preference to obtain alignment loss:
    \begin{align}\label{u-r-b-1}
       \hat{\theta} = \sum_{i=1}^N w_i \mu_i, \ L_1 = \sum_{i=1}^N w_i^2 \sigma_i^2.
    \end{align}
\end{lemma}

Learning only each mean $\mu_i$, benchmark 1 needs a large labeler number $N$ for a small loss, motivating other schemes.

\textit{Benchmark 2: Weighted Median Scheme.}
The popular non-monetary ``weighted median'' scheme (e.g., \citealp{wang2024positive,buening2025strategyproof}) re-organizes labelers' feedback $\{m_i(\theta_i)\}_{i=1}^N$ in an increasing order as $m_{j_1} \leq \cdots \leq m_{j_N}$ and commits to the weighted median $\hat{\theta} = m_{j_{n}}$ as its final decision, where $n$ is the minimal index whose cumulative weights on both sides stay at most $\tfrac{1}{2}$.
As \eqref{e2} is singly-peaked at each labeler $i$'s $\theta_i$, the following holds.
\begin{lemma}\label{3.3}
Each labeler $i$$\in$$[N]$ truthfully feedbacks his preference under the weighted median scheme, 
i.e., $m_{i}(\theta_{i})$=$\theta_{i}$. 

\end{lemma}

Substituting the weighted median feedback into \eqref{e5}, we derive the closed-form alignment loss for uniform $\{\theta_i\}_{i=1}^N$ below. Later, we relax the analysis to general $\theta_i$ distributions.

\begin{lemma}\label{lemma-2}
Given each labeler $i$'s preference $\theta_i\sim U[A,B]$ and the same
weight $w_i=\frac{1}{N}$ for $i\in[N]$, the system's alignment loss in
\eqref{e5} under the weighted median scheme\footnote{We choose the $\lceil N/2\rceil$th smallest feedback as the
weighted median, i.e., the minimal index $n$ under equal
weights.} is
\begin{equation}
L_2=
\begin{cases}
\dfrac{\sigma^2}{N}, & \text{if } N \text{ is even},\\[2mm]
\dfrac{(N-1)}{N(N+2)}\,\sigma^2, & \text{if } N \text{ is odd}.
\end{cases}
\label{eq:L2new}
\end{equation}
$L_2$ strictly decreases in $N$ along each parity class and vanishes
as $\Theta(\sigma^2/N)$ when $N\to\infty$.

\end{lemma}

Though truthful, benchmark~2 commits to the single $\lceil N/2\rceil$th report and discards nearly all the elicited information, still incurring a large alignment loss for a small labeler number $N$. Both benchmarks thus motivate a new mechanism keeping truthful feedback informative.

\section{Our New Mechanism Design: PAID}\label{S4}

We now design a PArtial Information Disclosure (PAID) mechanism to decrease the system's alignment loss.

\subsection{Introduction of Our PAID Mechanism}\label{S4.1}

According to our analysis of benchmark 2 above, it is too costly for the system to ensure each labeler $i$'s truthful feedback of precise $\theta_i$. Instead, we no longer expect each labeler to feedback precisely a point but a range of preference.
As each labeler $i$'s loss in \eqref{e2} is singly-peaked at $\theta_i$, he may truthfully feedback a range containing it. We thus partition $[A_i, B_i]$ into $K_i$ sub-intervals and ask which one his $\theta_i$ belongs to, redefining his feedback space $\bar{M}_i$ below.

\begin{definition}[New Feedback Space $\bar{M}_i$ in PAID]\label{D1} 
    The system partitions labeler $i$'s interval $[A_i, B_i]$ into $K_i$ connected sub-intervals $\Theta_i$=$\{[\theta_{i,k-1},$ $\theta_{i,k}]\}_{k=1}^{K_i}$, where $\theta_{i,0}$=$A_i$, $\theta_{i,K_i}$=$B_i$, and $\{\theta_{i,k}\}_{k=0}^{K_i}$ strictly increases in $k$. Each labeler $i$ then feedbacks $m_i = k$ in space $\bar{M}_i = \{1, \cdots, K_i\}$ to indicate $\theta_i \in [\theta_{i,k-1},\theta_{i,k}]$.
\end{definition}

As each labeler $i$ may have distinct $[A_i, B_i]$, we may partition differently, and the sub-intervals must be designed to ensure truthful feedback in $\bar{M}_i$. Benchmark 1 is the special case of $K_i=1$ for any $i\in[N]$. We now introduce our PAID.

\begin{definition}[PAID Mechanism]\label{D2}
The system designs the PAID mechanism as follows.

1) Step 1: The system determines each labeler $i$'s sub-interval number $K_i$ and set $\Theta_i$, where $\{\theta_{i,k}\}_{k=1}^{K_i-1}$ for any $K_i\geq 2$ are solutions to
\begin{align}
&\big(\theta_{i,k} - w_i \mathbb{E}[\theta_i|\theta_i\in[\theta_{i,k-1}, \theta_{i,k}]] -  \sum_{j\ne i,j\in[N]} w_j\mu_j\big)^2 \nonumber \\
&=\!\! \big(\theta_{i,k} -w_i \mathbb{E}[\theta_i|\theta_i\in[\theta_{i,k}, \theta_{i,k+1}]] - \!\!\!\!\!\!\!\! \sum_{j\ne i,j\in[N]} w_j\mu_j \big)^2, \label{eq5}
    \end{align} 
$k \in [K_i-1]$, with $\mathbb{E}[\theta_i|\theta_i\in[\theta_{i,k-1}, \theta_{i,k}]]$ the conditional mean of $\theta_i$ on the sub-interval.

2) Step 2: Labeler $i$ feedbacks $m_i(\theta_i)$$\in$$\bar{M}_i$ to minimize \eqref{e2}.

3) Step 3: The system then determines the final preference:
  \begin{align} 
  &\hat{\theta}^*(\{\hat{\theta}_i(m_i(\theta_i))\}_{i=1}^N) = \sum_{i\in[N]} w_i \hat{\theta}_i(m_i(\theta_i)), \ \text{where} \nonumber \\
&\hat{\theta}_i(k) = \mathbb{E}[\theta_i|\theta_i\in[\theta_{i,k-1}, \theta_{i,k}]], k \in [K_i].\label{e6}
\end{align}
\end{definition}

{The core idea of PAID is the indifference condition \eqref{eq5}, where a labeler at boundary $\theta_{i,k}$ incurs the same expected loss from reporting sub-interval $k$ or $k\!+\!1$, eliminating any benefit from misreporting.} Different from the Crawford and Sobel style cheap-talk games \cite{crawford1982strategic} that consider one or two senders observing the same state and reporting a point, our PAID aggregates $N$ labelers with heterogeneous preference observations and asks each to report only a sub-interval containing his preference.

The next proposition shows that our PAID mechanism in Definition~\ref{D2} ensures each labeler $i$'s truthful feedback of the sub-interval containing his $\theta_i$, proved by \eqref{e2}'s convexity.
\begin{proposition}\label{p-4.3}
Our PAID mechanism in Definition~\ref{D2} is truthful such that each labeler $i$ truthfully feedbacks: $$m_i^*(\theta_i) = \{k|\theta_i \in [\theta_{i,k-1}, \theta_{i,k}], \ 1\leq k \leq K_i{\}.}$$

\end{proposition}

{Our PAID's truthfulness holds in Bayesian equilibrium, i.e., in expectation over the other labelers' private preferences.} We then give a sufficient condition for a non-trivial sub-interval number $K_i \geq 2$ under any continuous PDF $f_i(\cdot)$.

\begin{lemma}\label{L7}
Given any continuous PDF $f_i(\cdot)$ of labeler $i$'s preference $\theta_i \in [A_i, B_i]$, his feedback sub-interval number $K_i$ in our PAID is no smaller than 2  as long as the following condition is satisfied:
\begin{align*}
    \frac{(2-w_i)A_i - w_i\mu_i}{2} < \sum_{j\ne i}^N w_j\mu_j < \frac{(2-w_i)B_i - w_i\mu_i}{2}.
\end{align*}
\end{lemma}

If the others' weighted mean $\sum_{j=1,j\ne i}^N w_j\mu_j$ lies close to labeler $i$'s realization range $[A_i, B_i]$ as above, he worries less about the aggregation disturbance from the others and is more easily persuaded to feedback truthfully in more partitioned sub-intervals, avoiding the uninformative $K_i$=1 that degenerates to benchmark 1.

\begin{algorithm}[t]
\caption{Solving sub-interval boundaries $\{\{\theta_{i,k}\}_{k=0}^{K_i}\}_{i=1}^N$ in \eqref{eq5} for general $\{\theta_i\}_{i=1}^N$ distributions.}
\begin{algorithmic}[1]
\REQUIRE Labeler number $N$, preference ranges $\{[A_i, B_i]\}_{i=1}^N$, PDFs $\{f_i(\cdot)\}_{i=1}^N$, means $\{\mu_i\}_{i=1}^N$, objectives $\{\mathbf{h}_{i}\}_{i=1}^N$, maximum rounds $\{T_i\}_{i=1}^N$, and precisions $\{\epsilon_i\}_{i=1}^N$.
\ENSURE Sub-interval boundaries  $\{\{\theta_{i,k}\}_{k=0}^{K_i^{max}}\}_{i=1}^N$.
\STATE{\textbf{Initialization}: $K_i\leftarrow2$, $\mathbf{s}_{i}^0 \leftarrow (s_{i,1}^0, \cdots, s_{i,K_i-1}^0)$, $t\leftarrow0$, $\mathbf{\Gamma}_1 \leftarrow \emptyset$, $\theta_{i,0} \leftarrow A_i$, $\theta_{i,K_i} \leftarrow B_i$.}
\STATE{Update $\mathbf{s}_{i}^{t+1} \leftarrow \mathbf{s}_{i}^{t} - {\mathbf{J}_{i}(\mathbf{s}_{i}^{t})}^{-1} \mathbf{h}_{i}(\mathbf{s}_{i}^{t})$ (pseudo-inverse if ${\mathbf{J}_{i}(\mathbf{s}_{i}^{t})}$ is singular) until $t \geq T_i$ or $\|\mathbf{s}_{i}^{t} - \mathbf{s}_{i}^{t-1}\|_2 \leq 10^{-\epsilon_i}$.}
\IF{converged at some $t < T_i$ with $\mathbf{s}_{i,k}^{t+1}$ strictly increasing in $k\in[K_i]$}
    \STATE{$\mathbf{\Gamma}_{K_i} \leftarrow \mathbf{s}_{i}^{t+1}$ and repeat Steps 1-3 with $K_i \leftarrow K_i + 1$.}
\ELSE
    \STATE{$K_i^{max} \leftarrow K_i-1$,  $\{\theta_{i,k}\}_{k=0}^{K_i^{max}} \leftarrow (A_i, \mathbf{\Gamma}_{K_i^{max}}, B_i)$.}
\ENDIF
\STATE{Repeat Steps 1-6 for all labelers $i \in [N]$.}
\end{algorithmic}
\label{alg1}
\end{algorithm}

We now introduce Algorithm~1 to solve each labeler $i$'s truthful sub-interval boundaries $\{\theta_{i,k}\}_{k=0}^{K_i}$ for any $\theta_i$ distribution.
Define vectors $\mathbf{s}_{i}^j = (s_{i,1}^j, \cdots, s_{i,K_i-1}^j)$ and objective functions
$\mathbf{h}_{i} := (h_{i,1}, \cdots, h_{i, K_i-1})$ such that \eqref{eq5} can be rewritten as $h_{i,k}(\theta_{i,k})=0$, with Jacobian matrix $\mathbf{J}_i(\mathbf{s})$.

Algorithm 1 initiates with $K_i=2$, incrementally increases the sub-interval number while solving $\mathbf{h}_{i}(\mathbf{s})=0$, and stops when monotonicity of the $\theta_{i,k}$ sequence in \eqref{eq5} almost fails, obtaining the largest feasible $K_i^{max}$ that supports labeler $i$'s truthful feedback. {As long as Lemma~\ref{L7} is satisfied, Algorithm~1 is always guaranteed to find an optimal $K_i^* \geq 2$ for each labeler $i$.} Algorithm~1 incurs a computational complexity of $O\big(\sum_{i=1}^N \sum_{K_i=2}^{K_i^{max}} K_i^3 \log_2 \epsilon_i\big)$, which is polynomial in each labeler's maximum sub-interval number $K_i^{max}$ and scalable with a large labeler number $N$. It also converges at a quadratic rate below.

\begin{proposition}\label{C9}
 Suppose that labeler $i$'s preference $\theta_i$ follows a truncated normal distribution. Denote $\boldsymbol{\theta}_i^*$ as a root of  $\mathbf{h}_{i}(\boldsymbol{\theta}_i^*)=0$ in Algorithm 1. There exists a positive $\delta > 0$ such that if $||\mathbf{s}_i^0 -\boldsymbol{\theta}_i^*|| < \delta$ holds, we have
    \begin{align*}
        \lim_{t \to \infty} \frac{||\mathbf{s}_i^{t+1} -\boldsymbol{\theta}_i^*||}{||\mathbf{s}_i^{t} -\boldsymbol{\theta}_i^*||} = 0.
    \end{align*}
    Besides, there exists a positive $M > 0$ such that for all $t \geq 0$,
    \begin{align*}
        ||\mathbf{s}_i^{t+1} -\boldsymbol{\theta}_i^*|| \leq M ||\mathbf{s}_i^{t} -\boldsymbol{\theta}_i^*||^2.
    \end{align*}
\end{proposition}

{In practice, PAID amounts to adding a small ordinal scale of three to five levels to existing annotation or voting interfaces, with each level mapping to a precomputed sub-interval of the labeler's preference distribution. Annotators face simple categorical inputs, letting PAID integrate into current large-scale feedback pipelines.}

\subsection{Optimization of PAID's Feedback Sub-Intervals}\label{S4.2}

For more engineering insights, we focus on each labeler $i$'s uniformly distributed preference $\theta_i \in U[A_i, B_i]$ and solve our PAID by backward induction. In Step 3, the system determines each $\hat{\theta}_i(m_i(\theta_i)=k) = (\theta_{i, k-1}+\theta_{i, k})/2$ in \eqref{e6}. Substituting into \eqref{eq5}, labeler $i$'s sub-interval boundaries $\{\theta_{i,k}\}_{k=1}^{K_i-1}$ in Step 1 solve
\begin{align}\label{e8}
    w_i\theta_{i,k+1} \!\!-\!\! 2(2-w_i)\theta_{i,k}\!\!+\!\! w_i\theta_{i,k-1} \!\!=\!\! -4\sum_{j\ne i}w_j\mu_j,
\end{align}
where $k \in[K_i-1]$. As \eqref{e8} is a linear, autonomous, second-order difference equation, its solution is the sum of a steady-state part with $\theta_{i,k}=\bar{\theta}_i$ for all $k \geq 0$ and the solution of the homogeneous part, giving the following.

\begin{proposition}\label{L1}
    Given each labeler $i$'s sub-interval number $K_i$ fixed in Step 1 of our PAID, the system determines his sub-interval boundaries in closed-form $\{\theta_{i,k}\}_{k=0}^{K_i}$ below:
    \begin{align}
         \theta_{i, k}=& \alpha_i(K_i) \bigg(\frac{(1+\sqrt{1-w_i})^2}{w_i}\bigg)^k + \frac{\sum_{j\ne i}w_j\mu_j}{1-w_i} \nonumber \\
        &+ \beta_i(K_i) \bigg(\frac{(1-\sqrt{1-w_i})^2}{w_i}\bigg)^k, \label{e}
           \end{align}
where $0\leq k \leq K_i$, $i \in [N]$, and $\alpha_i(K_i)$ and $\beta_i(K_i)$ are closed-form constants.

\end{proposition}

It remains to decide each labeler $i$'s sub-interval number $K_i$. By \eqref{e5} and Proposition~\ref{L1}, our PAID's alignment loss admits a closed form and decreases with each $K_i$ by extracting more accurate $\theta_i$ information, while $K_i$=1 degenerates to benchmark 1. We thus design each $K_i$ as large as possible while keeping the solutions in \eqref{e} strictly increasing in $k$ for truthful feedback, solving the optimal $K_i^*$ below.

\begin{proposition}\label{p-3}
  In our PAID mechanism, the optimal sub-interval number $K_i^*$ for each labeler $i$'s feedback space $\bar{M}_i$ to minimize its alignment loss is
\begin{align}\label{K_i^*}
    K_i^* = \begin{cases}
\Big\lfloor\log_{x} \frac{C_s+\sqrt{C_s^2-4x}}{2} \Big\rfloor,& \text{if} \ \bar{\mu}_{-i} \mathrel{{<}} A_i, \\
        \infty,& \text{if} \ \bar{\mu}_{-i} \in {[A_i, B_i]},  \\
\Big\lfloor\log_{x} \frac{C_b+\sqrt{C_b^2-4x}}{2} \Big\rfloor,& \text{if} \ \bar{\mu}_{-i} \mathrel{{>}} B_i,
    \end{cases}
\end{align}
where $x = \frac{(1+\sqrt{1-w_i})^2}{w_i}$, $\bar{\mu}_{-i} = \frac{\sum_{j\ne i }^N w_j\mu_j}{1-w_i}$, and
\begin{align*}
        &C_s = (x+1)\frac{B_i - \bar{\mu}_{-i}}{A_i - \bar{\mu}_{-i}}, \
        C_b = (x+1)\frac{A_i - \bar{\mu}_{-i}}{B_i - \bar{\mu}_{-i}}.
    \end{align*}
\end{proposition}

For labeler $i$ to truthfully feedback, he considers the effect of the others' expected mean preference ${\bar{\mu}_{-i}}$ in the aggregation. If ${\bar{\mu}_{-i}}$ is within his preference region, they are similar and the system can persuade him to follow $K_i^*=\infty$ and reveal more information. If ${\bar{\mu}_{-i}}$ is outside his region, he intends to manipulate the aggregation and the system only decides a finite $K_i^*$ to keep his truthful feedback in rough sub-intervals. Even under $K_i^* \to \infty$, the first and the last sub-intervals never vanish, keeping each labeler's actual $\theta_i$ hidden for his truthful feedback.

\section{Performance Analysis of PAID}\label{S5}

Besides truthfulness, we now show our PAID's efficiency advantages over the two benchmarks.    
Combining the closed-form design and the optimal $\{K_i^*\}_{i=1}^N$ above, we obtain the system's alignment loss in \eqref{e5} of our PAID mechanism.
\begin{lemma}\label{co-3}
Given each labeler $i$'s preference $\theta_i \in U[A_i, B_i]$ with the same mean $\mu_i = \mu$ for any $i \in [N]$,  the system's alignment loss of our PAID mechanism is
\begin{align}\label{e-c}
        L^* = \sum_{i=1}^N  \frac{(1-w_i)w_i^2}{4-w_i}\sigma_i^2.
\end{align}

Further, if each labeler $i \in [N]$ has the preference $\theta_i \sim U[A, B]$ in the same interval and has the same weight $w_i = \frac{1}{N}$, $L^*$ in \eqref{e-c} decreases with $N$$\geq$2 and tends to 0 as $N$$\to$$\infty$. 

\end{lemma}

Like benchmark 1's $L_1$, our PAID's loss $L^*$ vanishes as the labeler number $N$ grows, yet with a much smaller magnitude for any $N$. We next quantify this advantage by the loss ratios against the two benchmarks.

\begin{proposition}\label{c-8}
Given each labeler $i$'s preference $\theta_i \in U[A_i, B_i]$ with the same mean $\mu_i = \mu$, $i \in [N]$, the ratio between our PAID's loss $L^*$ in \eqref{e-c} and benchmark 1's $L_1$ in \eqref{u-r-b-1} is 
\begin{align}\label{ee}
        r_1 = \frac{L^*}{L_1} = \frac{\sum_{i=1}^N \frac{(1-w_i)w_i^2}{4-w_i}\sigma_i^2}{\sum_{j=1}^N w_j^2\sigma_j^2},
\end{align}
where $r_1\leq\frac{1}{4}$. If further $\theta_i \sim U[A, B]$ and $w_i = \frac{1}{N}$ for $i \in [N]$, $r_1$ increases with $N$ and tends to $\frac{1}{4}$ as $N\to\infty$.

\end{proposition}

Our PAID substantially reduces the alignment loss over benchmark~1 for any $N$. As benchmark 1 performs its best as $N\rightarrow \infty$, the ratio $r_1$ reaches $\frac{1}{4}$  then.
{Benchmark~1 ignores the strategic reports. If the system instead commits to averaging them, each labeler shades his report as $m_i(\theta_i)=\min\{1,\max\{0,N\theta_i-\frac{N-1}{2}\}\}$ in the symmetric Bayesian equilibrium, which retains more information than the prior mean. Our PAID still outperforms it as follows.}

\begingroup
\begin{proposition}\label{p-cba}
{Given each labeler $i$'s preference $\theta_i\sim U[0,1]$ and the same weight $w_i=\frac{1}{N}$, $i\in[N]$, committed averaging incurs the alignment loss $L_1^{e}=\frac{(N-1)^2}{N^3}\sigma^2$ in the symmetric Bayesian equilibrium, and the ratio between our PAID's loss $L^*$ in \eqref{e-c} and $L_1^{e}$ is
\begin{equation*}
r_1^{e}=\frac{L^*}{L_1^{e}}=\frac{N^2}{(4N-1)(N-1)},
\end{equation*}
which decreases from $\frac{4}{7}$ at $N=2$ to $\frac{1}{4}$ as $N\to\infty$.}
\end{proposition}
\endgroup

We next compare our PAID with benchmark 2.

\begin{proposition}\label{c-9}
Given each labeler $i$'s preference $\theta_i\sim U[A,B]$ and the same weight $w_i=\frac{1}{N}$, $i\in[N]$, the ratio between our PAID's loss $L^{*}$ in \eqref{e-c} and benchmark 2's $L_2$ in \eqref{eq:L2new} is
\begin{equation}
r_2=\frac{L^{*}}{L_2}=
\begin{cases}
\dfrac{N+2}{4N-1}, & \text{if } N \text{ is odd},\\[2mm]
\dfrac{N-1}{4N-1}, & \text{if } N \text{ is even},
\end{cases}
\label{eq:r2new}
\end{equation}
where $\frac{1}{7}\le r_2\le \frac{5}{11}$ for any $N\ge 2$, with the odd branch decreasing and the even branch increasing to $\frac{1}{4}$ as $N\to\infty$.

\end{proposition}

The
worst case of $r_2$ occurs at $N=3$, where our PAID still more than
halves the alignment loss of benchmark~2. As the labeler number $N$
grows, the odd and even branches of $r_2$ converge to $\frac{1}{4}$
from above and below, respectively, letting our PAID asymptotically reduce
the alignment loss of both benchmarks by exactly a factor of $4$.

Later in the section of case study, we further examine our PAID under a more general truncated normal preference distribution via end-to-end LLM fine-tuning.

\section{Extension to Inaccurate Human Belief}\label{S6}

We now extend our PAID to the challenging case where the system holds inaccurate human belief of each labeler $i$'s preference distribution. $\theta_i$'s range changes from the deterministic $[A_i, B_i]$ to $[A_i-n_i, B_i+n_i]$, where the random noise $n_i \in [-D, D]$ is unknown to the system, with $A_i+B_i=2\mu_i$, $D\in{[0, \frac{B_i-A_i}{2})}$, and each PDF $f_i(\cdot)$ symmetric around its mean, i.e., $f_i(\mu_i - x) = f_i(\mu_i + x)$ for any $x$.

Our PAID now determines each labeler $i$'s sub-interval boundaries according to his $\theta_i$'s largest possible range of $[A_i-D, B_i+D]$, similarly to our design above. It stays truthful under such inaccurate priors, as formalized below.

\begin{proposition}\label{p4}
     Suppose that each labeler $i$'s preference $\theta_i$ follows a symmetric PDF $f_i(\cdot)$ in a range of $[A_i-n_i, B_i+n_i]$ with mean $\mu_i$  and unknown $n_i \in [-D, D]$ for $i\in[N]$. The system optimally determines each labeler $i$'s sub-interval boundaries to be $\theta_{i,0}$=$A_i$$-$$D$, $\theta_{i,K_i}$=$B_i$$+$$D$ and $\{\theta_{i,k}\}_{k=1}^{K_i^*-1}$ as the solutions to
    \begin{align*}
         &(\theta_{i,k} - w_i E[\theta_i|\theta_i\in[\theta_{i,k-1}, \theta_{i,k}]] - \sum_{j\ne i}w_j\mu_j)^2 \\
         =&(\theta_{i,k} - w_i E[\theta_i|\theta_i\in[\theta_{i,k}, \theta_{i,k+1}]] - \sum_{j\ne i}w_j\mu_j)^2,
    \end{align*}
    where $k\in[K_i^*-1]$ and $K_i^*$ is optimally decided as labeler $i$'s largest sub-interval number such that $\{\theta_{i,k}\}_{k=0}^{K_i^*}$ is a strictly increasing sequence.
    Each labeler $i$ will truthfully feedback the index of the sub-interval containing his $\theta_i$: $$m_i^*(\theta_i) = \{k|\theta_i \in [\theta_{i,k-1}, \theta_{i,k}], \ k \in [K_i^*]{\}.}$$

\end{proposition}

The system only enlarges each labeler's boundary range to cover the worst-case noise $D$, keeping truthful feedback at the cost of coarser sub-intervals.

We define the system's alignment loss increment $\Delta L^*$ caused by the uncertain preference bounds as follows:
\begin{align}\label{D_L}
    \Delta L^* = \mathbb{E}_{\{\theta_i\}_{i=1}^N, \{n_i\}_{i=1}^N}[L^*] - \mathbb{E}_{\{\theta_i\}_{i=1}^N}[L^*|n_i=0].
\end{align}

A robust design should keep this increment small even under the worst-case noise, and we bound it below.

\begin{proposition}\label{c-11}
    Given each labeler $i$'s preference $\theta_i \sim U[A_i-n_i, B_i+n_i]$ and any realized noise $n_i \sim U[-D, D]$ for any $i$$\in$$[N]$, the system's alignment loss increment $\Delta L^*$ in \eqref{D_L} is limited as $O(D^2)$.

\end{proposition}

The quadratic order indicates that a small belief error inflates our PAID's alignment loss only marginally, keeping its efficiency advantages under inaccurate priors.

{Besides inaccurate beliefs, a labeler may feedback randomly or maliciously instead of minimizing \eqref{e2}. As our PAID only accepts indices in $\bar{M}_i$, such a labeler shifts the aggregate by at most $w_i(B_i-A_i)$, which bounds the damage below.}

\begingroup
\begin{proposition}\label{p-mal}
{Suppose that the labelers in a set $\mathcal{M}\subseteq[N]$ feedback arbitrary indices in their feedback spaces while the others truthfully feedback as in Proposition~\ref{p-4.3}. Our PAID's alignment loss $L_{mal}$ then satisfies
\begin{equation*}
L_{mal}\leq\Big(\sqrt{L^*}+\sum_{i\in\mathcal{M}}w_i(B_i-A_i)\Big)^2.
\end{equation*}
If further $\theta_i\sim U[0,1]$ and $w_i=\frac{1}{N}$ for $i\in[N]$ with $|\mathcal{M}|=m$, then $L_{mal}\leq\big(\sqrt{L^*+\frac{m}{12N^2}}+\frac{m}{3N}\big)^2$, which vanishes as $N\to\infty$ when $m=o(N)$.}
\end{proposition}
\endgroup

\section{Case Study: Aligning LLMs}\label{S7}

In this section, we evaluate our PAID via end-to-end fine-tuning of
up to 7B LLMs on real-world preference datasets under
truncated normal labeler preferences beyond our uniform-distribution
analysis, comparing against SOTA preference-optimization
methods.

\subsection{Experimental Setup}

{\textit{Labeler preferences.} We sample 5,000 preference pairs from each of UltraFeedback \cite{cui2024ultrafeedback}, HelpSteer2 \cite{wang2024helpsteer2}, and Nectar \cite{zhu2024starling}, holding out 500 for evaluation, to fine-tune Qwen2.5-1.5B-Instruct, Qwen2.5-3B with supervised fine-tuning only, and Mistral-7B-SFT. Our main regime uses five equally weighted labelers with truncated normal preferences and opposed biases up to $\pm0.30$.}

{\textit{Strategic behavior and training.} Facing the averaging practice (benchmark~1), each labeler uses an endpoint attack, while under benchmark~2 and our PAID he reports truthfully, and under committed averaging (BNE) he plays the Bayesian equilibrium report above. Benchmarks~1--2 and BNE train on continuous targets with QLoRA-based IPO ($\beta=0.1$). To match the binary supervision of SimPO~\cite{meng2024simpo}, SimPER~\cite{xiao2025simper}, and D2PO~\cite{shao2025earlier}, our PAID trains with the same IPO on binary labels $b\sim\mathrm{Bernoulli}(\hat{\theta})$. The SOTA baselines train on the original preference pairs.}

{\textit{Evaluation.} Following \citet{zheng2024judging}, we use GPT-4o to judge 500 held-out prompts per seed over three seeds (pooled $n=1500$), reporting win rates $(\text{win}+0.5\times\text{tie})\times100\%$ \citep{dubois2023alpacafarm} with 95\% bootstrap confidence intervals. See Appendix~\ref{Ap-T} for details.}

\subsection{Experimental Results}

\begin{figure}[t]
    \centering
    \includegraphics[width=\linewidth]{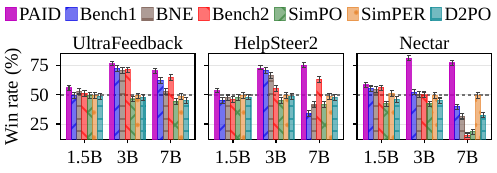}
    \Description{Grouped bar charts of win rates against the base model for PAID trained on binary labels, benchmarks 1 and 2, BNE, SimPO, SimPER, and D2PO on UltraFeedback, HelpSteer2, and Nectar at the 1.5B, 3B, and 7B scales, with confidence intervals and a dashed parity line at 50 percent.}
    \caption{{Win rates versus the base model across datasets and model scales (95\% confidence intervals; dashed line: 50\% parity).}}
    \label{fig-A}
\end{figure}

\textit{Overall comparison.} Figure~\ref{fig-A} shows each method's win rate over the base model versus the model scale, across the three datasets. It indicates that our PAID{, trained only on binary labels, stays significantly above the 50\% parity in all nine dataset-scale cells and attains the highest win rate among all methods in each, reaching $81.1\%$ on Nectar with the 3B model}, consistent with Propositions~\ref{c-8} and~\ref{c-9}. {At the 7B scale on Nectar, benchmarks~1 and~2 fall to $39.6\%$ and $15.5\%$, while our PAID reaches $77.0\%$.}

\begin{figure}[t]
    \centering
    \includegraphics[width=\linewidth]{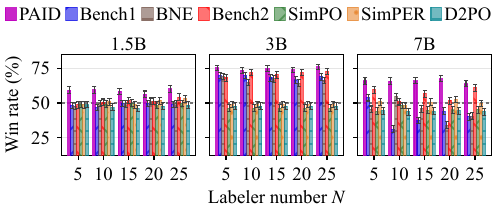}
    \Description{Grouped bar charts of win rates against the base model versus the labeler number from 5 to 25 at the 1.5B, 3B, and 7B scales on UltraFeedback for the same seven methods.}
    \caption{{Win rates versus the base model over labeler number $N$ at three scales on UltraFeedback (95\% confidence intervals; dashed line: 50\% parity).}}
    \label{fig-sweep-main}
\end{figure}

\textit{Labeler-number effect.} Figure~\ref{fig-sweep-main} shows the win rates over the base model versus the labeler number $N$ from 5 to 25 on UltraFeedback, at the three model scales. It indicates that our PAID {trained on binary labels} stays significantly above parity in all 15 cells and wins {85 of 90} head-to-head comparisons against the {six} baselines with the remaining {five} statistical ties, consistent with our PAID's truthfulness guarantee in Proposition~\ref{p-4.3} for any labeler number. {Please refer to Appendix~\ref{Ap-T} for additional experimental results.}

\section{Conclusion}\label{S9}

We study how an LLM system can truthfully aggregate crowdsourced preference feedback from strategic labelers without monetary incentives. We show that both the averaging practice and the truthful weighted median can incur a large alignment loss, and design PAID to provably cut it to at most 1/4 of the averaging practice, {4/7 of committed averaging in Bayesian equilibrium,} and 5/11 of the weighted median while remaining robust to inaccurate beliefs {and malicious feedback}. Extending PAID to iterative alignment with accumulating feedback is promising future work. {Validating PAID with real strategic human labelers is another important direction.}

\section*{Acknowledgments}
{The work was supported by the Guangdong Provincial Key Lab of Integrated Communication, Sensing and Computation for Ubiquitous Internet of Things (No. 2023B1212010007).}

\begingroup
\small
\bibliography{test}
\endgroup

\clearpage
\onecolumn
\appendix
\setcounter{secnumdepth}{2}
\setcounter{tocdepth}{2}
\setcounter{figure}{0}
\setcounter{table}{0}
\setcounter{equation}{0}
\setcounter{theorem}{0}
\renewcommand{\thesection}{\Alph{section}}
\renewcommand{\thesubsection}{\thesection.\arabic{subsection}}
\makeatletter
\def\addcontentsline#1#2#3{%
  \addtocontents{#1}{\protect\contentsline{#2}{#3}{\thepage}{}}}
\makeatother

\begin{center}{\Huge \textsc{Technical Supplement}}\end{center}

\vspace{0.5em}
\renewcommand{\contentsname}{Table of Contents}
\tableofcontents

\clearpage

\renewcommand{\thefigure}{S\arabic{figure}}
\renewcommand{\thetable}{S\arabic{table}}
\renewcommand{\theequation}{S\arabic{equation}}
\section{Additional Experimental Results on LLM Fine-Tuning}\label{Ap-T}

This appendix records the full experimental configuration and results behind the case study of the main text.

{We sample 5,000 preference pairs from each of three preference datasets (UltraFeedback \cite{cui2024ultrafeedback}, HelpSteer2 \cite{wang2024helpsteer2}, and Nectar \cite{zhu2024starling}), holding out 500 for evaluation, to fine-tune three base models (Qwen2.5-1.5B-Instruct, Qwen2.5-3B with supervised fine-tuning only, and Mistral-7B-SFT). Each labeler's truncated normal preference is supported on $[0,1]$. In the main regime the five labelers have equal weights, with noise standard deviations within $[0.05,0.12]$.}

\subsection{Strategic Corruption and Aggregation Implementations}

Each labeler $i$'s latent preference $\theta_i$ is drawn from a
truncated normal distribution centered at the dataset's native
ground-truth score (0.85 for the preferred response and 0.15 for the
other) shifted by a fixed per-labeler bias, with per-labeler noise. The
main regime uses $N=5$ labelers with opposed biases
$(+0.30, -0.25, 0.00, +0.20, -0.30)$ and noise standard deviations
$(0.08, 0.10, 0.05, 0.12, 0.10)$. The labeler-number sweep uses biases
linearly spaced over $[+0.30, -0.30]$. Facing the
averaging practice, each labeler follows the endpoint corruption model
used in our experiments, reporting the endpoint of his support that
pulls the aggregate toward his own preference. This endpoint coincides
with the one-shot clipped best response whenever the unconstrained
optimal report lies beyond the selected endpoint; for interior optima,
the endpoint rule defines the corruption benchmark rather than the
exact best response. Under the truthful mechanisms of
benchmark~2 and our PAID, labelers report truthfully, as guaranteed by
Lemma~{2} and Proposition~{1}. Benchmark~1 is implemented
as the deployed averaging practice applied to the strategic reports,
$\hat{\theta} = \sum_i w_i m_i$. {Its theoretical counterpart is the prior-only decision of Lemma~{1}, which ignores the reports.} Benchmark~2 takes
the weighted median of the reports, and our PAID aggregates the
conditional means of the sub-intervals returned by Algorithm~1. {Committed averaging in Bayesian equilibrium (BNE) applies the averaging rule to equilibrium reports, where labeler $i$ reports
\begin{align*}
m_i(\theta_i)=\min\Big\{B_i,\max\Big\{A_i,\frac{\theta_i-\sum_{j\ne i}w_jc_j}{w_i}\Big\}\Big\}
\end{align*}
with $c_j$ the mean of labeler $j$'s report under the empirical distribution of his preference. We solve this fixed point by damped iteration, which reaches the same equilibrium from every starting point with a residual below $10^{-11}$ and reproduces the closed form of Proposition~{6} under uniform preferences.}

\subsection{Training and Judging Protocol}

The aggregated continuous targets train each base model with IPO at
$\beta = 0.1$ under identical settings across all aggregation rows,
namely learning rate $5\times10^{-5}$, effective batch size 16 (per-device
batch 4 with gradient accumulation 4 at 1.5B/3B, and 2 with
accumulation 8 at 7B), three epochs, AdamW with a linear schedule and
warmup ratio 0.1, fp16, and QLoRA fine-tuning (4-bit NF4 double
quantization, LoRA rank 16, $\alpha = 32$, dropout 0.05 on all
projection modules). {Our PAID with binary labels trains with the same IPO settings on $b=\mathbf{1}\{U<\hat{\theta}\}$ for each pair, where $U\sim U(0,1)$ is drawn from a fixed random stream per training seed, so that $\mathbb{E}[b]=\hat{\theta}$. The 3B base model is Qwen2.5-3B with supervised fine-tuning only, namely one epoch of LoRA fine-tuning on UltraChat-200k with the chat-template token embeddings trained, merged into the base weights, as for Mistral-7B-SFT.} SimPO ($\beta = 2.0$, $\gamma = 1.0$), SimPER, and D2PO
($\beta = 2.0$, $\gamma = 1.0$, decay 0.9) are trained on the datasets'
clean ground-truth pairs for one epoch at learning rate
$5\times10^{-6}$ with the same batch and QLoRA settings, and
never see the strategic corruption, serving as clean-label reference points on
the training-objective axis. All hyperparameters are adopted a priori
from each method's reference implementation and our pipeline defaults,
with a single value per hyperparameter, no per-method search, and
identical settings shared across the aggregation mechanisms for
comparability. Each training and evaluation job ran on one NVIDIA Tesla V100-SXM2
32GB GPU of a cluster node with two Intel Xeon Gold 6126 CPUs (2.60GHz)
and 251 GB RAM, under Ubuntu 24.04 LTS with NVIDIA driver 580.95.05 and
CUDA 12.4, using Python 3.10.20, PyTorch 2.6.0, Transformers 5.8.0,
TRL 1.4.0, PEFT 0.19.1, bitsandbytes 0.49.2, and Datasets 4.8.5. Model quality is judged by
GPT-4o (snapshot gpt-4o-2024-11-20) with an MT-Bench style pairwise
prompt that asks for exactly one verdict token among [[A]], [[B]], and
[[T]]. Response positions are independently swapped with probability
50\% per pair (fixed seed 0) and unswapped at scoring. Any unparseable
verdict counts as a tie. The win rate is defined as
$(\text{win} + 0.5\,\text{tie})\times 100$. Each pairing is judged on
$n = 500$ prompts per seed with generation temperature 0.7, pooled over
three seeds (42/43/44, $n = 1500$), and all intervals are 95\%
percentile bootstrap confidence intervals of the win-lose margin,
resampling the pooled judged pairs 10{,}000 times. The three-seed protocol applies to Figures~2 and~3 of the main text, where PAID uses binary labels and the aggregation benchmarks use continuous targets.

\subsection{Full Head-to-Head Results}

Table~\ref{tab-full} reports the win rate of our PAID against
each baseline for all three datasets and three scales.

\begin{table}[!htbp]
\centering
{\caption{Win rates (\%) of our PAID with binary labels against each baseline
(columns) across datasets and scales, with the 3B row on the SFT-only base. $^{*}$ and $^{\dagger}$ mark comparisons whose
95\% bootstrap confidence interval lies entirely above and below parity. By point
estimate, our PAID is above parity in 51 of the 63 comparisons. By confidence interval, 47 of 63 are statistically
significant wins, 12 are statistical ties, and 4 are losses, with all 9 wins against the base model, 14 of 27 on the
aggregation axis (Bench1, Bench2, BNE), and 24 of 27 on the objective axis (SimPO, SimPER, D2PO).}
\label{tab-full}
\begin{tabular}{llccccccc}
\toprule
Dataset & Scale & Bench1 & Bench2 & BNE & SimPO & SimPER & D2PO & Base \\
\midrule
UltraFeedback & 1.5B & 58.5$^{*}$ & 58.1$^{*}$ & 58.2$^{*}$ & 55.9$^{*}$ & 58.8$^{*}$ & 58.8$^{*}$ & 55.9$^{*}$ \\
UltraFeedback & 3B (SFT) & 49.8 & 48.1 & 49.0 & 76.0$^{*}$ & 75.1$^{*}$ & 75.5$^{*}$ & 76.6$^{*}$ \\
UltraFeedback & 7B-Mistral & 49.6 & 50.9 & 60.8$^{*}$ & 70.7$^{*}$ & 67.4$^{*}$ & 69.5$^{*}$ & 70.3$^{*}$ \\
HelpSteer2 & 1.5B & 52.6$^{*}$ & 52.0 & 51.1 & 50.4 & 47.2$^{\dagger}$ & 48.0 & 53.3$^{*}$ \\
HelpSteer2 & 3B (SFT) & 43.7$^{\dagger}$ & 56.2$^{*}$ & 48.9 & 69.1$^{*}$ & 63.9$^{*}$ & 66.6$^{*}$ &72.4$^{*}$ \\
HelpSteer2 & 7B-Mistral & 72.9$^{*}$ & 46.9$^{\dagger}$ & 65.5$^{*}$ & 66.7$^{*}$ & 59.3$^{*}$ & 60.2$^{*}$ & 75.1$^{*}$ \\
Nectar & 1.5B & 49.6 & 48.5 & 47.0$^{\dagger}$ & 60.6$^{*}$ & 54.8$^{*}$ & 58.4$^{*}$ & 58.3$^{*}$ \\
Nectar & 3B (SFT) & 74.1$^{*}$ & 76.0$^{*}$ & 75.2$^{*}$ & 80.9$^{*}$ & 81.3$^{*}$ & 80.6$^{*}$ & 81.1$^{*}$ \\
Nectar & 7B-Mistral & 74.4$^{*}$ & 90.3$^{*}$ & 78.6$^{*}$ & 82.8$^{*}$ & 68.5$^{*}$ & 77.1$^{*}$ & 77.0$^{*}$ \\
\bottomrule
\end{tabular}}
\end{table}

Table~\ref{tab-vsbase} complements Table~\ref{tab-full} by reporting
each fine-tuned method's win rate against the base model.
{Our PAID with binary labels is above parity in all nine cells, and its
win rate exceeds those of the preference-optimization
baselines by up to 58.7 percentage points (Nectar at the 7B scale,
where SimPO drops to 18.3\%). }

\begin{table}[!htbp]
\centering
\caption{Win rates (\%) of each fine-tuned method (columns)
against the base model across datasets and scales (3-seed pooled,
$n=1500$ per cell). $^{*}$ and $^{\dagger}$ mark 95\% bootstrap
confidence intervals entirely above and below parity, respectively.
{The 3B row uses the SFT-only base, and our PAID uses binary labels.} Our PAID trains on truthful sub-interval reports from strategic labelers, while SimPO,
SimPER, and D2PO train on the datasets' clean ground-truth pairs.}
\label{tab-vsbase}
{\begin{tabular}{llccccccc}
\toprule
Dataset & Scale & \makecell{PAID\\(binary)} & Bench1 & Bench2 & BNE & SimPO & SimPER & D2PO \\
\midrule
UltraFeedback & 1.5B & 55.9$^{*}$ & 49.5 & 51.1 & 52.9$^{*}$ & 49.2 & 49.4 & 48.5 \\
UltraFeedback & 3B (SFT) & 76.6$^{*}$ & 72.4$^{*}$ & 71.1$^{*}$ & 70.6$^{*}$ & 46.3$^{\dagger}$ & 48.9 & 47.7 \\
UltraFeedback & 7B-Mistral & 70.3$^{*}$ & 61.9$^{*}$ & 64.5$^{*}$ & 52.9$^{*}$ & 44.0$^{\dagger}$ & 48.4 & 45.0$^{\dagger}$ \\
HelpSteer2 & 1.5B & 53.3$^{*}$ & 44.9$^{\dagger}$ & 45.8$^{\dagger}$ & 47.2$^{\dagger}$ & 47.3$^{\dagger}$ & 49.5 & 48.0 \\
HelpSteer2 & 3B (SFT) & 72.4$^{*}$ & 70.7$^{*}$ & 55.1$^{*}$ & 66.2$^{*}$ & 44.9$^{\dagger}$ & 49.5 & 48.8 \\
HelpSteer2 & 7B-Mistral & 75.1$^{*}$ & 34.1$^{\dagger}$ & 62.9$^{*}$ & 42.0$^{\dagger}$ & 41.9$^{\dagger}$ & 48.7 & 47.8 \\
Nectar & 1.5B & 58.3$^{*}$ & 54.9$^{*}$ & 55.8$^{*}$ & 54.7$^{*}$ & 42.1$^{\dagger}$ & 50.9 & 46.0$^{\dagger}$ \\
Nectar & 3B (SFT) & 81.1$^{*}$ & 52.3 & 49.7 & 50.3 & 42.2$^{\dagger}$ & 49.4 & 44.8$^{\dagger}$ \\
Nectar & 7B-Mistral & 77.0$^{*}$ & 39.6$^{\dagger}$ & 15.5$^{\dagger}$ & 31.6$^{\dagger}$ & 18.3$^{\dagger}$ & 49.4 & 32.7$^{\dagger}$ \\
\bottomrule
\end{tabular}}
\end{table}

\textbf{Length-controlled robustness.} {The headline Nectar cell with the 3B model of our PAID with binary labels against the base model is 81.1\% on the
full pooled set ($n=1500$) and 65.1\% on the length-matched subset
($n=136$), which remains significantly above parity.}\looseness=-1

{\textbf{Degenerate runs.} Four runs whose answers degenerated into non-language text (at least half of the 500 answers flagged by repeated word trigrams, non-ASCII or punctuation characters, quotation marks, title-case words, or non-word tokens) were retrained once with the same seed, and three recovered. The remaining one, BNE on Nectar with Mistral-7B-SFT at seed 44 (72\% of its answers flagged after retraining), stays in the pooled results, as does benchmark~1 on HelpSteer2 with Mistral-7B-SFT at seed 42, whose answers are also degenerate (0.2\% win rate against the base model).}

\subsection{Labeler-Number Sweep}

The sweep figure of the main text plots the labeler-number sweep at
all three scales for all methods. Table~\ref{tab-sweep} reports the
full numbers for our PAID {with binary labels}, the two aggregation benchmarks{, and BNE}, and
Table~\ref{tab-sweep-clean} for the SOTA baselines. {Our PAID stays above both benchmarks at each $N$, and the weighted median stays above averaging in 14 of the 15 cells.}

\begin{table}[!htbp]
\centering
{\caption{Win rates (\%) against the base model versus the
labeler number $N$ (3-seed pooled, $n=1500$ per cell), with our PAID trained on binary labels and the 3B columns on the
SFT-only base. In direct head-to-head judging, our PAID versus benchmark~1 and versus BNE are statistically significant
wins in all 15 cells each, and versus benchmark~2 in 10 of 15, with statistical ties at the 3B scale for $N\geq10$ and
at the 7B scale for $N=25$.}
\label{tab-sweep}
\setlength{\tabcolsep}{4pt}
\begin{tabular}{lcccccccccccc}
\toprule
 & \multicolumn{4}{c}{Qwen2.5-1.5B} & \multicolumn{4}{c}{Qwen2.5-3B (SFT)} & \multicolumn{4}{c}{Mistral-7B-SFT} \\
$N$ & PAID & B1 & B2 & BNE & PAID & B1 & B2 & BNE & PAID & B1 & B2 & BNE \\
\midrule
5 & 59.3 & 48.2 & 48.7 & 47.8 & 75.4 & 69.7 & 68.1 & 69.3 & 65.9 & 53.9 & 59.4 & 45.3 \\
10 & 59.4 & 46.8 & 50.4 & 49.5 & 73.6 & 69.8 & 71.9 & 64.9 & 65.8 & 31.1 & 51.1 & 54.5 \\
15 & 58.3 & 49.6 & 51.8 & 49.5 & 74.8 & 68.1 & 70.3 & 67.4 & 66.1 & 37.3 & 56.6 & 45.7 \\
20 & 56.3 & 49.6 & 51.3 & 51.2 & 73.9 & 66.6 & 71.7 & 64.4 & 67.6 & 44.1 & 51.6 & 33.9 \\
25 & 60.2 & 48.9 & 54.2 & 49.4 & 76.1 & 68.8 & 73.0 & 66.3 & 64.1 & 40.0 & 61.0 & 40.3 \\
\bottomrule
\end{tabular}}
\end{table}

\begin{table}[!htbp]
\centering
\caption{Win rates (\%) of the SOTA baselines against
the base model versus the labeler number $N$ (3-seed pooled, $n=1500$
per cell). The SOTA baselines train on the datasets' clean ground-truth pairs, independently of the strategic reports. All labeler-number settings use the same held-out prompts. At the 1.5B and 7B scales, the baselines are trained and evaluated separately for each $N$. {In direct head-to-head judging over the sweep, our PAID with binary labels versus SimPO, SimPER, and D2PO is a statistically significant win in all 15 cells each. The 3B columns use the SFT-only base, whose sweep reuses the UltraFeedback cell's baseline models and verdicts, so their values are identical across $N$.}}
\label{tab-sweep-clean}
\begin{tabular}{lccccccccc}
\toprule
 & \multicolumn{3}{c}{Qwen2.5-1.5B} & \multicolumn{3}{c}{{Qwen2.5-3B (SFT)}} & \multicolumn{3}{c}{Mistral-7B-SFT} \\
$N$ & SimPO & SimPER & D2PO & SimPO & SimPER & D2PO & SimPO & SimPER & D2PO \\
\midrule
5 & 48.9 & 48.7 & 49.0 & {46.3} & {48.9} & {47.7} & 44.2 & 50.9 & 44.3 \\
10 & 49.2 & 50.8 & 47.0 & {46.3} & {48.9} & {47.7} & 48.1 & 48.1 & 43.7 \\
15 & 49.9 & 48.5 & 46.0 & {46.3} & {48.9} & {47.7} & 44.8 & 50.5 & 44.2 \\
20 & 48.5 & 51.5 & 47.7 & {46.3} & {48.9} & {47.7} & 44.9 & 52.4 & 44.3 \\
25 & 49.6 & 52.9 & 48.5 & {46.3} & {48.9} & {47.7} & 45.0 & 49.5 & 43.6 \\
\bottomrule
\end{tabular}
\end{table}

\subsection{Scope of the Experimental Results}

{The reported comparisons concern the strategic-labeler regime and the training protocol above. They do not establish uniform superiority under honest or weakly strategic feedback, binary-only source datasets, or other training regimes. In particular, under honest feedback, interval coarsening can discard useful information, and the weighted median can outperform PAID.}\looseness=-1

\section{Proof of Lemma 1}\label{Ap-A}

The min-problem of benchmark 1 in the main text is equal to
\begin{align*}
    \min_{\hat{\theta}} \hat{\theta}^2 - 2\mathbb{E}_{\{\theta_i\}_{i=1}^N}\bigg[\sum_{i=1}^N w_i \theta_i\bigg] \hat{\theta}+ \mathbb{E}_{\{\theta_i\}_{i=1}^N}\bigg[\bigg(\sum_{i=1}^N w_i \theta_i\bigg)^2\bigg],
\end{align*}
which has an obvious solution of 
\begin{align}\label{ht}
    \hat{\theta} = \mathbb{E}_{\{\theta_i\}_{i=1}^N}\bigg[\sum_{i=1}^N w_i \theta_i\bigg] = \sum_{i=1}^N w_i \mu_i
\end{align}
due to its convexity in $\hat{\theta}$. Substituting $\hat{\theta}$ in \eqref{ht} to the min-problem, we can obtain the system's MSE $L_1$ in {(3)} of benchmark 1. 

\section{Proof of Lemma 2}\label{Ap-B}

The weighted median scheme of the main text is formally defined as follows.
\begin{sdefinition}{S1}[Weighted Median Scheme]\label{wm}
The system first re-organizes labelers' preference feedback $\{m_i(\theta_i)\}_{i=1}^N$ in an increasing order as $m_{j_1} \leq \cdots \leq m_{j_N}$.  It then chooses the weighted median  $\hat{\theta} = m_{j_{n}}$ as its final decision, where
\begin{align*}
n = \min \big\{k\big|\textstyle\sum_{i < k} w_{j_i} \leq \tfrac{1}{2}, \sum_{i > k} w_{j_i} \leq \tfrac{1}{2}, 1\leq k \leq N\big\}.
\end{align*}
\end{sdefinition}

Denote $m_{j_1} \leq \cdots \leq m_{j_N}$ as the labelers' increasing, resorted messages $\{m_i\}_{i=1}^N$. At benchmark 2 of the weighted median scheme, the system always determines the final decision $\hat{\theta} = m_{j_n}$, where
\begin{align*}
    n = \min \bigg\{k\bigg| \sum_{i < k} w_{j_i} \leq \frac{1}{2}, \sum_{i > k} w_{j_i} \leq \frac{1}{2}, 1\leq k \leq N.\bigg\}.
\end{align*} 
We then have each labeler $i$'s loss in {(1)} of benchmark 2 as follows:
\begin{align}\label{loss-i}
    \ell_i(\theta_i, m_{j_n}) 
    = \mathbb{E}_{\{\theta_j\}_{j = 1, j\ne i}^N, \{m_i(\theta_i)\}_{i=1}^N  }
    \big[\big(\theta_i - m_{j_n}\big)^2\big].
\end{align}
We prove in the following that each labeler $i$ cannot obtain a smaller loss by misreporting his preference $\theta_i$ for every possible $\theta_i$ and $m_{j_n}$ realization, given the remaining $N-1$ labelers truthfully messaging their preference realizations.

i) Suppose that $\theta_i = m_{j_n}$. In this case, labeler $i$ incurs no loss by truthfully reporting his $\theta_i$ realization. He thus does not misreport.\looseness=-1

ii) Suppose that $\theta_i < m_{j_n}$. In this case, labeler $i$ incurs the same loss as truthful messaging if he misreports any $m_i(\theta_i) < \theta_i$ since the weighted median $m_{j_n}$ does not change. Misreporting a $m_i(\theta_i) > \theta_i$ will lead to the weighted median $m_{j_n}' \geq m_{j_n}$, which cannot decrease his loss due to his convex loss and $\theta_i < m_{j_n} \leq m_{j_n}'$.  He thus does not misreport.\looseness=-1

iii) Suppose that $\theta_i > m_{j_n}$. In this case, labeler $i$ incurs the same loss as truthful messaging if he misreports any $m_i(\theta_i) > \theta_i$ since the weighted median $m_{j_n}$ does not change. Misreporting a $m_i(\theta_i) < \theta_i$ will lead to the weighted median $m_{j_n}' \leq m_{j_n}$, which cannot decrease his loss due to his convex loss and $m_{j_n}' \leq m_{j_n} < \theta_i$.  He thus does not misreport.\looseness=-1

In summary, each labeler $i$ cannot obtain a smaller loss by misreporting for every possible $\theta_i$ and $m_{j_n}$ realization. To minimize his loss in \eqref{loss-i}, he will always truthfully message his $\theta_i$ realization and the weighted median scheme is thus truthful.

\section{Proof of Lemma 3}\label{Ap-C}

Since both the sample mean and any order statistic are equivariant
under the affine map $\theta\mapsto A+(B-A)\theta$, the loss $L_2$
scales by $(B-A)^2$ under this map. It thus suffices to prove the
result for $\theta_i\sim U[0,1]$, where $\sigma^2=\frac{1}{12}$, and to
express the final result through $\sigma^2$.

We first determine the median index. Under equal weights
$w_i=\frac{1}{N}$, the two conditions in Definition~\ref{wm} read
$\frac{k-1}{N}\le\frac{1}{2}$ and $\frac{N-k}{N}\le\frac{1}{2}$, i.e.,
$\frac{N}{2}\le k\le\frac{N}{2}+1$. The minimal integer satisfying both
is $n=\lceil N/2\rceil$, which equals $\frac{N+1}{2}$ for an odd $N$
and $\frac{N}{2}$ for an even $N$.\looseness=-1

Denote $X_{(1)}\le\cdots\le X_{(N)}$ as the order statistics of
$\{\theta_i\}_{i=1}^N$ and $\bar{X}=\frac{1}{N}\sum_{i=1}^N\theta_i$.
Since $X_{(n)}\sim\mathrm{Beta}(n,N-n+1)$, we have
\begin{equation}
\mathbb{E}\big[X_{(n)}^2\big]=\frac{n(n+1)}{(N+1)(N+2)}.
\label{eq:appC-second}
\end{equation}
For uniform order statistics, the product moments satisfy (e.g.,
\cite{david2003order})
\begin{equation}
\mathbb{E}\big[X_{(j)}X_{(k)}\big]=\frac{j(k+1)}{(N+1)(N+2)},\quad j\le k.
\label{eq:appC-product}
\end{equation}
Summing (\ref{eq:appC-product}) over all positions, we obtain
\begin{align}
\mathbb{E}\big[\bar{X}X_{(n)}\big]
&=\frac{1}{N}\sum_{k=1}^{N}\mathbb{E}\big[X_{(n)}X_{(k)}\big]\notag\\
&=\frac{(n+1)\sum_{k=1}^{n-1}k+n(n+1)+n\sum_{k=n+1}^{N}(k+1)}{N(N+1)(N+2)}\notag\\
&=\frac{n\big[(N+1)(N+2)-(n+1)\big]}{2N(N+1)(N+2)},
\label{eq:appC-cross}
\end{align}
where the last equality uses $\sum_{k=1}^{n-1}k=\frac{n(n-1)}{2}$ and
$\sum_{k=n+1}^{N}(k+1)=\frac{(N+1)(N+2)}{2}-\frac{(n+1)(n+2)}{2}$.
Besides,
$\mathbb{E}[\bar{X}^2]=\mathrm{Var}(\bar{X})+\big(\mathbb{E}[\bar{X}]\big)^2
=\frac{1}{12N}+\frac{1}{4}$.

Expanding $L_2=\mathbb{E}\big[(\bar{X}-X_{(n)})^2\big]
=\mathbb{E}[\bar{X}^2]-2\,\mathbb{E}[\bar{X}X_{(n)}]+\mathbb{E}[X_{(n)}^2]$
and combining (\ref{eq:appC-second}) with (\ref{eq:appC-cross}),
\begin{align}
\mathbb{E}[X_{(n)}^2]-2\,\mathbb{E}[\bar{X}X_{(n)}]
&=\frac{n\big[(n+1)(N+1)-(N+1)(N+2)\big]}{N(N+1)(N+2)}\notag\\
&=-\frac{n(N+1-n)}{N(N+2)},
\end{align}
which yields the unified closed form
\begin{equation}
L_2=\frac{1}{12N}+\frac{1}{4}-\frac{n(N+1-n)}{N(N+2)},\quad
n=\Big\lceil \frac{N}{2}\Big\rceil.
\label{eq:appC-unified}
\end{equation}
For an even $N$, $n=\frac{N}{2}$ gives
$n(N+1-n)=\frac{N(N+2)}{4}$. Hence, the last term in
(\ref{eq:appC-unified}) equals $\frac{1}{4}$ and $L_2=\frac{1}{12N}
=\frac{\sigma^2}{N}$. For an odd $N$, $n=\frac{N+1}{2}$ gives
$n(N+1-n)=\frac{(N+1)^2}{4}$, yielding
\begin{equation}
L_2=\frac{1}{12N}+\frac{1}{4}-\frac{(N+1)^2}{4N(N+2)}
=\frac{N-1}{12N(N+2)}=\frac{(N-1)\,\sigma^2}{N(N+2)}.
\end{equation}
Scaling back to $U[A,B]$ gives {(4)}.

Finally, we verify the monotonicity claims. The even branch
$\frac{\sigma^2}{N}$ strictly decreases in $N$. For the odd branch
$g(N)=\frac{N-1}{N(N+2)}$, we have
$g'(N)=\frac{-N^2+2N+2}{\big(N(N+2)\big)^2}<0$ for $N\ge 3$. For the
parity comparison, $L_2(2k+1)<L_2(2k)$ is equivalent to
$(2k)^2<(2k+1)(2k+3)$, and $L_2(2k+1)<L_2(2k+2)$ is equivalent to
$2k(2k+2)<(2k+1)(2k+3)$, both of which hold for any $k\ge 1$. Since
$\frac{(N-1)\sigma^2}{N(N+2)}\le L_2\le\frac{\sigma^2}{N}$,
$L_2=\Theta(\sigma^2/N)$. We then finish the proof.\looseness=-1

\textit{Remark (general distributions).} For i.i.d.\ preferences with
continuous density $f$, mean $\mu$, and median $m$, the joint central
limit theorem of the sample mean and the sample median \cite{ferguson1996course} gives
$L_2=(\mu-m)^2+\frac{c}{N}+o\!\left(\frac{1}{N}\right)$, where
$c=\sigma^2+\frac{1}{4f(m)^2}-2\,\mathrm{Cov}_{\infty}$ and
$\mathrm{Cov}_{\infty}=\mathbb{E}\big[(\theta-\mu)\big(\mathbf{1}\{\theta>m\}-\tfrac{1}{2}\big)\big]/f(m)$.
Hence, if labelers' preferences are skewed ($\mu\neq m$), $L_2$
converges to $(\mu-m)^2>0$ while $L_1$ vanishes, and benchmark~2
eventually performs even worse than benchmark~1. If preferences are
symmetric, both losses decay as $\Theta(1/N)$, with $c=\sigma^2$ for
the uniform distribution and $c\approx 0.58\,\sigma^2$ for a truncated
normal.

\section{Proof of Proposition 1}\label{Ap-E}

Let us first simplify each labeler $i$'s loss in {(1)} of our mechanism. The system's final decision of our mechanism is $\hat{\theta}(\{\hat{\theta}_i(m_i(\theta_i))\}_{i=1}^N) = \sum_{i=1}^N w_i \hat{\theta}_i(m_i(\theta_i))$. Substituting this to {(1)}, we have 
\begin{align}\label{A-F-1}
    &\ell_i(\theta_i, \hat{\theta}(\{m_i(\theta_i)\}_{i=1}^N)) \nonumber  \\
    = &\mathbb{E}_{\{\theta_j\}_{j = 1, j\ne i}^N, \{m_i(\theta_i)\}_{i=1}^N  }
    \big[\big(\theta_i - \hat{\theta}(\{m_i(\theta_i)\}_{i=1}^N)\big)^2\big] \nonumber \\
    = &\mathbb{E}_{\{\theta_j\}_{j = 1, j\ne i}^N, \{m_i(\theta_i)\}_{i=1}^N  }
    \big[\big(\theta_i - w_i\hat{\theta}_i(m_i(\theta_i)) - \sum_{j\ne i}w_j\hat{\theta}_j(m_j(\theta_j)) \big)^2\big] \nonumber \\
    = &\big(\theta_i - w_i\hat{\theta}_i(m_i(\theta_i)) \big)^2 +\mathbb{E}_{\{\theta_j\}_{j = 1, j\ne i}^N, \{m_i(\theta_i)\}_{i=1}^N  }
    \big[\big(\sum_{j\ne i}w_j\hat{\theta}_j(m_j(\theta_j)) \big)^2\big] \nonumber \\
    &- 2 \big(\theta_i - w_i\hat{\theta}_i(m_i(\theta_i)) \big) \sum_{j\ne i}w_j\mathbb{E}_{\theta_j,m_j(\theta_j)}\big[\hat{\theta}_j(m_j(\theta_j)) \big].
\end{align}
Since
\begin{align}
    &\mathbb{E}_{\{\theta_j\}_{j = 1, j\ne i}^N, \{m_i(\theta_i)\}_{i=1}^N  }
    \big[\big(\sum_{j\ne i}w_j\hat{\theta}_j(m_j(\theta_j)) \big)^2\big] \nonumber \\
    =&\mathbb{E}_{\{\theta_j\}_{j = 1, j\ne i}^N, \{m_i(\theta_i)\}_{i=1}^N  }
    \big[\big(\sum_{j\ne i}w_j^2\hat{\theta}_j^2(m_j(\theta_j)) \big)+ \sum_{j\ne i}\sum_{k\ne j, i} w_j w_k \hat{\theta}_j(m_j(\theta_j))\hat{\theta}_k(m_k(\theta_k))\big] \nonumber \\
    =& \sum_{j\ne i}w_j^2 \mathbb{E}_{\theta_j, m_j(\theta_j)  }[\hat{\theta}_j^2(m_j(\theta_j))] \nonumber \\
    &+ \sum_{j\ne i}\sum_{k\ne j, i} w_j w_k \mathbb{E}_{\theta_j, m_j(\theta_j)}[\hat{\theta}_j(m_j(\theta_j))] \mathbb{E}_{\theta_k, m_k(\theta_k)}[\hat{\theta}_k(m_k(\theta_k))]\nonumber \\
    =& \sum_{j\ne i}w_j^2 \bigg(\mathbb{E}_{\theta_j, m_j(\theta_j)  }^2[\hat{\theta}_j(m_j(\theta_j))] + \mathtt{V}_{\theta_j, m_j(\theta_j)  }[\hat{\theta}_j(m_j(\theta_j))]\bigg)\nonumber \\
    &+ \sum_{j\ne i}\sum_{k\ne j, i} w_j w_k \mathbb{E}_{\theta_j, m_j(\theta_j)}[\hat{\theta}_j(m_j(\theta_j))] \mathbb{E}_{\theta_k, m_k(\theta_k)}[\hat{\theta}_k(m_k(\theta_k))]\nonumber \\
    =& \sum_{j\ne i}\bigg(w_j \mathbb{E}_{\theta_j, m_j(\theta_j)  }[\hat{\theta}_j(m_j(\theta_j))]\bigg)^2 +\sum_{j\ne i}\sum_{k\ne j, i} w_j w_k \mathbb{E}_{\theta_j, m_j(\theta_j)}[\hat{\theta}_j(m_j(\theta_j))] \mathbb{E}_{\theta_k, m_k(\theta_k)}[\hat{\theta}_k(m_k(\theta_k))] \nonumber \\
    &+ \sum_{j\ne i}w_j^2 \bigg( \mathtt{V}_{\theta_j, m_j(\theta_j)  }[\hat{\theta}_j(m_j(\theta_j))]\bigg) \nonumber \\
    =&\bigg(\sum_{j\ne i}w_j \mathbb{E}_{\theta_j, m_j(\theta_j)  }[\hat{\theta}_j(m_j(\theta_j))]\bigg)^2 +  \sum_{j\ne i}w_j^2 \bigg( \mathtt{V}_{\theta_j, m_j(\theta_j)  }[\hat{\theta}_j(m_j(\theta_j))]\bigg).\label{A-F-2}
\end{align}
Substituting \eqref{A-F-2} into \eqref{A-F-1}, we have
\begin{align}\label{A-F-3}
    &\ell_i(\theta_i, \hat{\theta}(\{m_i(\theta_i)\}_{i=1}^N)) \nonumber  \\
    = &\big(\theta_i - w_i\hat{\theta}_i(m_i(\theta_i)) \big)^2 +\bigg(\sum_{j\ne i}w_j \mathbb{E}_{\theta_j, m_j(\theta_j)  }[\hat{\theta}_j(m_j(\theta_j))]\bigg)^2 - 2 \big(\theta_i - w_i\hat{\theta}_i(m_i(\theta_i)) \big) \sum_{j\ne i}w_j\mathbb{E}_{\theta_j,m_j(\theta_j)}\big[\hat{\theta}_j(m_j(\theta_j)) \big] \nonumber \\
    &+ \sum_{j\ne i}w_j^2 \bigg( \mathtt{V}_{\theta_j, m_j(\theta_j)  }[\hat{\theta}_j(m_j(\theta_j))]\bigg) \nonumber \\
    =& \bigg(\theta_i - w_i \hat{\theta}_i(m_i(\theta_i)) -\sum_{j\ne i}^N w_j\mathbb{E}_{\theta_j, m_j|\theta_j}[ \hat{\theta}_j(m_j(\theta_j))]\bigg)^2 + \sum_{j\ne i}^N w_j \mathtt{V}_{\theta_j,m_j|\theta_j}[\hat{\theta}_j(m_j(\theta_j))].
\end{align}
In the following, we first prove the truthfulness of another mechanism, and will then show that it is equivalent to the mechanism in the proposition.\looseness=-1

\begin{slemma}{S1}\label{F}
    By choosing $\theta_{i,0} = A_i$, $\theta_{i, K_i} = B_i$ and $\{\theta_{i,k}\}_{k=1}^{K_i-1}$ for any $K_i\geq 2$ as the solutions to
\begin{align}\label{A-eq5}
&\bigg(\theta_{i,k} - w_i \mathbb{E}[\theta_i|\theta_i\in[\theta_{i,k-1}, \theta_{i,k}]] - \sum_{j\ne i}^N w_j\mathbb{E}_{\theta_j, m_j|\theta_j}[ \hat{\theta}_j(m_j(\theta_j))]\bigg)^2 \nonumber\\
=& \bigg(\theta_{i,k} -w_i \mathbb{E}[\theta_i|\theta_i\in[\theta_{i,k}, \theta_{i,k+1}]] - \sum_{j\ne i}^N w_j\mathbb{E}_{\theta_j, m_j|\theta_j}[ \hat{\theta}_j(m_j(\theta_j))]\bigg)^2,  
    \end{align}
the system's partial information disclosure mechanism in Definition~{2} is truthful. Each labeler $i$ truthfully messages the index of the partition containing his preference realization, i.e., $$m_i^*(\theta_i) = \{k|\theta_i \in [\theta_{i,k-1}, \theta_{i,k}], 1\leq k \leq K_i{\}.}$$
\end{slemma}
\noindent\textit{Proof.}
We simplify \eqref{A-eq5} for further analysis. Since $\{\theta_{i,k}\}_{k=0}^{K_i}$ is a strictly increasing sequence in $k$, we have
\begin{align}\label{A-F-4}
    \mathbb{E}[\theta_i|\theta_i\in[\theta_{i,k-1}, \theta_{i,k}]] \leq \mathbb{E}[\theta_i|\theta_i\in[\theta_{i,k}, \theta_{i,k+1}]].
\end{align}
We simplify \eqref{A-eq5} due to \eqref{A-F-4} as
\begin{align}\label{A-F-5}
    &\theta_{i,k} - w_i \mathbb{E}[\theta_i|\theta_i\in[\theta_{i,k-1}, \theta_{i,k}]] - \sum_{j\ne i}^N w_j\mathbb{E}_{\theta_j, m_j|\theta_j}[ \hat{\theta}_j(m_j(\theta_j))] \nonumber\\
=& -\theta_{i,k} +w_i \mathbb{E}[\theta_i|\theta_i\in[\theta_{i,k}, \theta_{i,k+1}]] + \sum_{j\ne i}^N w_j\mathbb{E}_{\theta_j, m_j|\theta_j}[ \hat{\theta}_j(m_j(\theta_j))]>0.
\end{align}

In the following, we first show that each labeler $i$ will not deviate from messaging $m_i(\theta_i) = k$ to $m_i(\theta_i) = k+1$ if his $\theta_i \in [\theta_{i,k-1}, \theta_{i,k}]$. Since $\theta_i \leq \theta_{i,k}$, according to \eqref{A-F-5}, we have
\begin{align}\label{A-F}
    &\theta_{i} - w_i \mathbb{E}[\theta_i|\theta_i\in[\theta_{i,k-1}, \theta_{i,k}]] - \sum_{j\ne i}^N w_j\mathbb{E}_{\theta_j, m_j|\theta_j}[ \hat{\theta}_j(m_j(\theta_j))] \nonumber\\
\leq& -\theta_{i} +w_i \mathbb{E}[\theta_i|\theta_i\in[\theta_{i,k}, \theta_{i,k+1}]] + \sum_{j\ne i}^N w_j\mathbb{E}_{\theta_j, m_j|\theta_j}[ \hat{\theta}_j(m_j(\theta_j))].
\end{align}

His loss in \eqref{A-F-3} with his message $m_i(\theta_i) = k$ is
\begin{align}\label{A-F-6} &\ell_i(\theta_i|m_i(\theta_i) = k) \nonumber \\
=& \bigg(\theta_i - w_i \mathbb{E}[\theta_i|\theta_i\in[\theta_{i,k-1},\theta_{i,k}]] -\sum_{j\ne i}^N w_j\mathbb{E}_{\theta_j, m_j|\theta_j}[ \hat{\theta}_j(m_j(\theta_j))]\bigg)^2 \nonumber \\
    &+ \sum_{j\ne i}^N w_j \mathtt{V}_{\theta_j,m_j|\theta_j}[\hat{\theta}_j(m_j(\theta_j))]
\end{align}
His loss in \eqref{A-F-3} with his message $m_i(\theta_i) = k+1$ is
\begin{align} \label{A-F-7}
&\ell_i(\theta_i|m_i(\theta_i) = k+1) \nonumber \\
=& \bigg(\theta_i - w_i \mathbb{E}[\theta_i|\theta_i\in[\theta_{i,k},\theta_{i,k+1}]] -\sum_{j\ne i}^N w_j\mathbb{E}_{\theta_j, m_j|\theta_j}[ \hat{\theta}_j(m_j(\theta_j))]\bigg)^2 \nonumber \\
    &+ \sum_{j\ne i}^N w_j \mathtt{V}_{\theta_j,m_j|\theta_j}[\hat{\theta}_j(m_j(\theta_j))]
\end{align}
To show $\ell_i(\theta_i|m_i(\theta_i) = k) \leq \ell_i(\theta_i|m_i(\theta_i) = k+1)$, according to \eqref{A-F-6} and \eqref{A-F-7}, we only need to show that 
\begin{align*}
    &\bigg(\theta_i - w_i \mathbb{E}[\theta_i|\theta_i\in[\theta_{i,k-1},\theta_{i,k}]] -\sum_{j\ne i}^N w_j\mathbb{E}_{\theta_j, m_j|\theta_j}[ \hat{\theta}_j(m_j(\theta_j))]\bigg)^2 \\
    \leq& \bigg(\theta_i - w_i \mathbb{E}[\theta_i|\theta_i\in[\theta_{i,k},\theta_{i,k+1}]] -\sum_{j\ne i}^N w_j\mathbb{E}_{\theta_j, m_j|\theta_j}[ \hat{\theta}_j(m_j(\theta_j))]\bigg)^2,
\end{align*}
which holds due to \eqref{A-F}. We further have  $\ell_i(\theta_i|m_i(\theta_i) = k) \leq  \ell_i(\theta_i|m_i(\theta_i) = k')$ for any $k' \geq k+1$ due to
\begin{align*}
    &\theta_{i} - w_i \mathbb{E}[\theta_i|\theta_i\in[\theta_{i,k-1}, \theta_{i,k}]] - \sum_{j\ne i}^N w_j\mathbb{E}_{\theta_j, m_j|\theta_j}[ \hat{\theta}_j(m_j(\theta_j))] \nonumber\\
\leq& -\theta_{i} +w_i \mathbb{E}[\theta_i|\theta_i\in[\theta_{i,k}, \theta_{i,k+1}]] + \sum_{j\ne i}^N w_j\mathbb{E}_{\theta_j, m_j|\theta_j}[ \hat{\theta}_j(m_j(\theta_j))] \nonumber \\
\leq & -\theta_{i} +w_i \mathbb{E}[\theta_i|\theta_i\in[\theta_{i,k'-1}, \theta_{i,k'}]] + \sum_{j\ne i}^N w_j\mathbb{E}_{\theta_j, m_j|\theta_j}[ \hat{\theta}_j(m_j(\theta_j))].
\end{align*}
With a similar analysis as above, we can obtain that $\ell_i(\theta_i|m_i(\theta_i) = k) \leq  \ell_i(\theta_i|m_i(\theta_i) = k-1)$ and $\ell_i(\theta_i|m_i(\theta_i) = k) \leq \ell_i(\theta_i|m_i(\theta_i) = k')$ for any $k' \leq k-1$. Therefore, each labeler $i$ incurs the smallest loss
by truthful messaging:
$$m_i^*(\theta_i) = \{k|\theta_i \in [\theta_{i,k-1}, \theta_{i,k}], 1\leq k \leq K_i{\}.}$$
We then finish the proof.\looseness=-1 \hfill $\square$

According to Lemma~\ref{F}, each labeler $i$ truthfully messages the partition containing his $\theta_i$ realization with the mechanism in \eqref{A-eq5}. Therefore, we have
\begin{align}\label{A-F-8}
    &\mathbb{E}_{\theta_j, m_j|\theta_j}[ \hat{\theta}_j(m_j(\theta_j))]  \\
    =& \sum_{k=1}^{K_i} \mathtt{Pr}(\theta_j \in [\theta_{j,k-1}, \theta_{j,k}]) \mathbb{E}[\theta_j|\theta_j \in [\theta_{j,k-1}, \theta_{j,k}]] 
    = \mathbb{E}[\theta_j] = \mu_j. \nonumber
\end{align}
Substituting \eqref{A-F-8} to \eqref{A-eq5}, we can obtain {(5)} in the proposition, which implies that our mechanism in {(5)} is truthful. We then finish the proof.\looseness=-1

\section{Proof of Lemma 4}\label{Ap-N}

If $K_i=2$, {(5)} becomes:
\begin{align}\label{e'}
    2\theta_{i,1} - w_i\frac{\int_{x=A_i}^{\theta_{i,1}} x f_i(x) dx  }{F_i(\theta_{i,1})} - w_i\frac{\int_{x=\theta_{i,1}}^{B_i} x f_i(x) dx  }{1 - F_i(\theta_{i,1})} = 2\sum_{j\ne i}^N w_j\mu_j.
\end{align}
Define a function $g(\theta_{i,1})$ to represent the left-hand side of \eqref{e'}:
\begin{align*}
    g(\theta_{i,1}) = 2\theta_{i,1} - w_i\frac{\int_{x=A_i}^{\theta_{i,1}} x f_i(x) dx  }{F_i(\theta_{i,1})} - w_i\frac{\int_{x=\theta_{i,1}}^{B_i} x f_i(x) dx  }{1 - F_i(\theta_{i,1})}.
\end{align*}
Since the PDF function $f_i(\cdot)$ is continuous as defined, we have the CDF function $F_i(\cdot)$ is also continuous. Further, the integrals $\int_{x=A_i}^{\theta_{i,1}} x f_i(x) dx$ and $\int_{x=\theta_{i,1}}^{B_i} x f_i(x) dx$ are continuous, too. According to L'Hôpital's rule, we have 
\begin{align*}
    &\lim_{\theta_{i,1}\to A_i} \frac{\int_{x=A_i}^{\theta_{i,1}} x f_i(x) dx  }{F_i(\theta_{i,1})} = \lim_{\theta_{i,1}\to A_i}\frac{\frac{\partial \int_{x=A_i}^{\theta_{i,1}} x f_i(x) dx}{\partial \theta_{i, 1}}}{ \frac{\partial F_i(\theta_{i,1})}{\partial \theta_{i, 1}} } = A_i, \\
    &\lim_{\theta_{i,1}\to B_i} \frac{\int_{x=\theta_{i,1}}^{B_i} x f_i(x) dx  }{1 - F_i(\theta_{i,1})} = \lim_{\theta_{i,1}\to B_i}\frac{\frac{\partial \int_{x=\theta_{i,1}}^{B_i} x f_i(x) dx}{\partial \theta_{i, 1}}}{ \frac{\partial (1 - F_i(\theta_{i,1}) )}{\partial \theta_{i, 1}} } = B_i. 
\end{align*}
Therefore, $g(\cdot)$ is a continuous function. Besides, we have
\begin{align*}
    &g(A_i) = (2-w_i)A_i - w_i\mu_i < 2\sum_{j\ne i}^N w_j\mu_j, \\
    &g(B_i) = (2-w_i)B_i - w_i\mu_i > 2\sum_{j\ne i}^N w_j\mu_j,
\end{align*}
from \eqref{e'}. According to the Intermediate value theorem, there exists at least one $\theta_{i,1}^*$ satisfying $g(\theta_{i,1}^*) =  2\sum_{j\ne i}^N w_j\mu_j$, which proves the existence of $\theta_{i,1}$ for $K_i = 2$. Therefore, the largest feasible $K_i$ is no less than 2. We then finish the proof.\looseness=-1

We further verify the condition of Lemma~{4} empirically. We sample 10{,}000 random configurations with two to seven labelers, truncated normal preferences with random means and noise levels on random supports $[A_i, B_i] \subset [0,1]$, and random normalized weights. The condition holds in 7{,}678 configurations, and the indifference equation of $K_i$=2 admits a strictly increasing boundary solution in every one of them, with no counterexample. Among the 2{,}322 configurations violating the condition, $K_i$=2 is infeasible in all but one, indicating that the condition is sufficient and nearly necessary. Besides, when every labeler shares the full support $[A_i, B_i]$=$[0, 1]$ as in our case study, the condition holds automatically in all 10{,}000 sampled configurations.

\section{Proof of Proposition 2}\label{Ap-O}

Proposition~{2} is obtained according to the following theorem.

\begin{theorem}[Theorem 3.5 in Section 3.3 of \cite{nocedal1999numerical}]\label{C9-}
    Given $\mathbf{h}_{i}: \mathcal{R}^{K_i-1} \rightarrow \mathcal{R}^{K_i-1}$ is continuously differentiable and $\boldsymbol{\theta}_i^*$ is a root of 
 $\mathbf{h}_{i}$ (i.e., $\mathbf{h}_{i}(\boldsymbol{\theta}_i^*)=0$) such that its Jacobian matrix $\mathbf{J}_i(\boldsymbol{\theta}_i^*)$ is non-singular. Then there exists a positive $\delta > 0$ such that if $||\mathbf{s}_i^0 -\boldsymbol{\theta}_i^*|| < \delta$, we have 
    \begin{align*}
        \lim_{t \to \infty} \frac{||\mathbf{s}_i^{t+1} -\boldsymbol{\theta}_i^*||}{||\mathbf{s}_i^{t} -\boldsymbol{\theta}_i^*||} = 0.
    \end{align*}
    If $\mathbf{J}_i(\cdot)$ is further Lipschitz continuous, there exists a positive $M > 0$ such that for all $t \geq 0$, 
    \begin{align*}
        ||\mathbf{s}_i^{t+1} -\boldsymbol{\theta}_i^*|| \leq M ||\mathbf{s}_i^{t} -\boldsymbol{\theta}_i^*||^2.
    \end{align*}
 \end{theorem}

The Jacobian matrix $\mathbf{J}_i(\boldsymbol{\theta}_i^*)$ under a truncated normal distribution is non-singular because the rank of this matrix is full, which is easy to check. Besides, the Jacobian matrix $\mathbf{J}_i(\boldsymbol{\theta}_i^*)$ under a truncated normal distribution is Lipschitz continuous since each $\mathbf{J}_i(\cdot)$ is differentiable and has bounded first derivative. We then finish the proof.\looseness=-1
 
\section{Proof of Proposition 3}\label{Ap-F}

The constants of the closed-form boundaries {(8)} in
Proposition~{3} of the main text are
\begin{align}
        &\alpha_i(K_i) = \frac{-\left(A_i -  \bar{\mu}_{-i}\right)\left(\frac{(1-\sqrt{1-w_i})^2}{w_i}\right)^{K_i} \!\!+\!\! B_i \!-\! \bar{\mu}_{-i}}{\left(\frac{(1+\sqrt{1-w_i})^2}{w_i}\right)^{K_i} - \left(\frac{(1-\sqrt{1-w_i})^2}{w_i}\right)^{K_i}}, \nonumber
    \end{align}
    \begin{align}
        &\beta_i(K_i) =  \frac{\left(A_i -  \bar{\mu}_{-i}\right)\left(\frac{(1+\sqrt{1-w_i})^2}{w_i}\right)^{K_i} + \bar{\mu}_{-i} - B_i}{\left(\frac{(1+\sqrt{1-w_i})^2}{w_i}\right)^{K_i} - \left(\frac{(1-\sqrt{1-w_i})^2}{w_i}\right)^{K_i}}. \nonumber
    \end{align}

Note that {(7)} is a linear, autonomous, second-order difference equation. We divide the equations in {(7)} into two parts, a steady-state part and a homogeneous part, and the solution to {(7)} is the sum of solutions of the two parts (e.g., \citealp{hoy2022mathematics}). The steady-state part implies that $\theta_{i,t} = \bar{\theta}_i$ for all $t \geq 0$. We substitute it to {(7)} and obtain 
\begin{align}\label{ss-p}
    \bar{\theta}_i = \frac{\sum_{j\ne i}w_j\mu_j}{1-w_i}.
\end{align}
The homogeneous part of the difference equation is given as follows:
\begin{align}\label{hm-p}
     \theta_{i,k+1} - \frac{2(2-w_i)}{w_i}\theta_{i,k}+ \theta_{i,k-1} = 0.
\end{align}
\eqref{hm-p} has a trivial solution of $\theta_{i,k} = 0$. The non-trivial homogeneous solution has the form of $\theta_{i,k} = c \lambda^k$, where $c \ne 0$ and $\lambda \ne 0$ are two constants (e.g., \citealp{hoy2022mathematics}). We substitute $\theta_{i,k}$ to \eqref{hm-p} and obtain
\begin{align}\label{hm-p-3}
    \lambda^{2} - \frac{2(2-w_i)}{w_i}\lambda + 1  = 0,
\end{align}
which is known as the characteristic equation of the homogeneous difference equation. The solutions to \eqref{hm-p-3} are known as the characteristic roots, which are
\begin{align}\label{hm-p-4}
    \lambda_1 = \frac{(1+\sqrt{1-w_i})^2}{w_i}, \ \lambda_2 = \frac{(1-\sqrt{1-w_i})^2}{w_i}.
\end{align}
Note that the two solutions in \eqref{hm-p-4} are linearly independent. Therefore, the homogeneous solution $\theta_{i,h}$ to \eqref{hm-p} has the following form:
\begin{align}\label{hm-p-5}
    \theta_{i,h} = \alpha_{i} \left(\frac{(1+\sqrt{1-w_i})^2}{w_i}\right)^k + \beta_{i} \left(\frac{(1-\sqrt{1-w_i})^2}{w_i}\right)^k,
\end{align}
where $\alpha_{i}$ and $\beta_{i}$ are constants. Together with \eqref{ss-p}, we are now able to give the solution to {(7)} as follows:
\begin{align}\label{eee}
    \theta_{i, k} = \alpha_{i}\left(\frac{(1+\sqrt{1-w_i})^2}{w_i}\right)^k + \beta_{i} \left(\frac{(1-\sqrt{1-w_i})^2}{w_i}\right)^k + \frac{\sum_{j\ne i}w_j\mu_j}{1-w_i}.
\end{align}
We can solve $\alpha_{i}$ and $\beta_{i}$ in \eqref{eee} according to the boundary conditions $\theta_{i, 0} = A_i$ and $\theta_{i, K_i} = B_i$. We then finish the proof.\looseness=-1

\section{Proof of Proposition 4}\label{Ap-H}

We first find the feasible range of $K_i$ to satisfy that $\{\theta_{i,k}\}_{k=0}^{K_i}$ is strictly increasing in $k$, which is equivalent to finding the condition for $\theta_{i, k+1} - \theta_{i, k} > 0$ for all $k \in [0, K_i-1]$. We have
\begin{align}\label{A-I-1}
    &\theta_{i, k+1} - \theta_{i, k} 
    =\frac{x-1}{x(x^{-K_i}-x^{K_i})}\bigg( x^{1+k} (x^{-K_i}(A_i - \bar{\mu}_{-i})-(B_i - \bar{\mu}_{-i}))  \nonumber \\
    &+ x^{-k}(x^{K_i}(A_i - \bar{\mu}_{-i})-(B_i - \bar{\mu}_{-i})) \bigg),
\end{align}
where $x = \frac{(1+\sqrt{1-w_i})^2}{w_i} > 1$ for $w_i \in (0, 1)$. Note that $\frac{x-1}{x(x^{-K_i}-x^{K_i})} < 0$ for $x > 1$ and $K_i \geq 1$. To find the feasible range of $K_i$ such that $\theta_{i, k+1} - \theta_{i, k} > 0$, it is equivalent to finding the condition of $K_i$ to satisfy
\begin{align}\label{A-I-2}
    g(k):=&x^{1+k} (x^{-K_i}(A_i - \bar{\mu}_{-i})-(B_i - \bar{\mu}_{-i})) \\
    &+ x^{-k}(x^{K_i}(A_i - \bar{\mu}_{-i})-(B_i - \bar{\mu}_{-i})) < 0. \nonumber
\end{align}

i) If $\frac{\sum_{j\ne i}w_j\mu_j}{1-w_i} \in {[A_i, B_i]}$, note that $g(k)$ in \eqref{A-I-2} is always negative with any $k \geq 0$. Therefore, the feasible range of $K_i$ is $[1, \infty]$.

ii) If $\frac{\sum_{j\ne i}w_j\mu_j}{1-w_i} \in {(-\infty, A_i)}$, we have $x^{-K_i}(A_i - \bar{\mu}_{-i})-(B_i - \bar{\mu}_{-i}) < 0$ due to $x > 1$. $g(k)$ in \eqref{A-I-2} is always negative if  $x^{K_i}(A_i - \bar{\mu}_{-i})-(B_i - \bar{\mu}_{-i}) < 0$, i.e., $K_i \leq \log_x \frac{B_i - \bar{\mu}_{-i}}{A_i - \bar{\mu}_{-i}}$. If $K_i > \log_x \frac{B_i - \bar{\mu}_{-i}}{A_i - \bar{\mu}_{-i}}$, we have $g(k)$ decreasing in $k$ due to $g'(k) < 0$. To ensure $g(k) < 0$ for all $k \geq 0$, we need to satisfy
\begin{align*}
    g(k=0) = (A_i - \bar{\mu}_{-i}) \bigg( \frac{x}{x^{K_i}} + x^{K_i} - (x+1) \frac{B_i - \bar{\mu}_{-i}}{A_i - \bar{\mu}_{-i}}\bigg) < 0,
\end{align*}
which is equivalent to
\begin{align}\label{A-I-3}
  K_i \leq   \log_{x} \frac{(x+1)\frac{B_i - \bar{\mu}_{-i}}{A_i - \bar{\mu}_{-i}} + \sqrt{\big((x+1)\frac{B_i - \bar{\mu}_{-i}}{A_i - \bar{\mu}_{-i}}\big)^2-4x}}{2}.
\end{align}
One can easily show the following inequality holds:
\begin{align*}
    \frac{(x+1)\frac{B_i - \bar{\mu}_{-i}}{A_i - \bar{\mu}_{-i}} + \sqrt{\big((x+1)\frac{B_i - \bar{\mu}_{-i}}{A_i - \bar{\mu}_{-i}}\big)^2-4x}}{2} > \frac{B_i - \bar{\mu}_{-i}}{A_i - \bar{\mu}_{-i}}, x > 1.
\end{align*}
Therefore, the feasible range of $K_i$ for $\frac{\sum_{j\ne i}w_j\mu_j}{1-w_i} \in {(-\infty, A_i)}$ is \eqref{A-I-3}.

iii) If $\frac{\sum_{j\ne i}w_j\mu_j}{1-w_i} \in {(B_i, \infty)}$, we have $x^{K_i}(A_i - \bar{\mu}_{-i})-(B_i - \bar{\mu}_{-i}) < 0$ due to $x > 1$. $g(k)$ in \eqref{A-I-2} is always negative if  $x^{-K_i}(A_i - \bar{\mu}_{-i})-(B_i - \bar{\mu}_{-i}) < 0$, i.e., $K_i \leq \log_x \frac{A_i - \bar{\mu}_{-i}}{B_i - \bar{\mu}_{-i}}$. If $K_i > \log_x \frac{A_i - \bar{\mu}_{-i}}{B_i - \bar{\mu}_{-i}}$, we have $g(k)$ increasing in $k$ due to $g'(k) > 0$. To ensure $g(k) < 0$ for all $k \geq 0$, we need to satisfy
\begin{align*}
    g(k=K_i-1) = (-A_i + \bar{\mu}_{-i}) \bigg( (\frac{x}{x^{K_i}} + x^{K_i})\frac{B_i - \bar{\mu}_{-i}}{A_i - \bar{\mu}_{-i}} - (x+1) \bigg) < 0,
\end{align*}
which is equivalent to
\begin{align}\label{A-I-4}
  K_i \leq   \log_{x} \frac{(x+1)\frac{A_i - \bar{\mu}_{-i}}{B_i - \bar{\mu}_{-i}} + \sqrt{\big((x+1)\frac{A_i - \bar{\mu}_{-i}}{B_i - \bar{\mu}_{-i}}\big)^2-4x}}{2}.
\end{align}
One can easily show the following inequality holds:
\begin{align*}
    \frac{(x+1)\frac{A_i - \bar{\mu}_{-i}}{B_i - \bar{\mu}_{-i}} + \sqrt{\big((x+1)\frac{A_i - \bar{\mu}_{-i}}{B_i - \bar{\mu}_{-i}}\big)^2-4x}}{2} > \frac{A_i - \bar{\mu}_{-i}}{B_i - \bar{\mu}_{-i}}, x > 1.
\end{align*}
Therefore, the feasible range of $K_i$ for $\frac{\sum_{j\ne i}w_j\mu_j}{1-w_i} \in (B_i, \infty)$ is \eqref{A-I-4}.

According to Corollary~\ref{co-2}, we have the system's MSE decreases with each $K_i$. Therefore, it is optimal for it to determine each integer $K_i$ as large as possible in the feasible range. We then have $K_i^*$ in {(9)} and finish the proof.

\begin{sproposition}{S1}\label{prop2}
    Given $\bar{\mu}_{-i} = \frac{\sum_{j\ne i }^N w_j\mu_j}{1-w_i}$ falls within $(A_i, B_i)$ for any $i \in [N]$, the system optimally designs the sub-interval boundaries $\{\theta_{i,k}\}_{k=0}^{K_i^*\to\infty}$ for PAID as $\theta_{i,0}$=$A_i$, $\theta_{i,\infty}$=$B_i$ and
  \begin{align}\label{tht}
        \theta_{i, k} \!\!=\!\! - (
 \bar{\mu}_{-i} - A_i) \bigg(\frac{(1-\sqrt{1-w_i})^2}{w_i}\bigg)^k \!\!+\!\! \bar{\mu}_{-i}, \ k < \infty,
    \end{align}
which ensures the first and the last sub-intervals do not vanish with $K_i^*\to\infty$:
\begin{align*}
    &\theta_{i, 1} - \theta_{i, 0} = (\bar{\mu}_{-i} - A_i)\bigg( 1 -  \frac{(1-\sqrt{1-w_i})^2}{w_i}\bigg) > 0, \\
    &\theta_{i, K_i^*} - \theta_{i, K_i^*-1} = B_i - \bar{\mu}_{-i} > 0.
\end{align*}
\end{sproposition}

Proposition~\ref{prop2} can be obtained directly from Propositions~{3} and ~{4}. We skip the trivial proof here.

\section{Proof of Lemma 5}\label{Ap-K}

We first establish the closed-form alignment loss of our PAID below.

\begin{scorollary}{S1}\label{co-2}
The system's alignment loss $L^*(\{K_i\}_{i=1}^N)$ in {(2)} of PAID admits a closed form, as derived below. Further, it decreases with each sub-interval number $K_i$, $i\in[N]$.
\end{scorollary}

We first give the closed form of the system's alignment loss of PAID stated in Corollary~\ref{co-2}:
\begin{align}\label{Lm}
       & L^*(\{K_i\}_{i=1}^N) = \nonumber \\
       &\sum_{i=1}^N \bigg\{ \frac{ \frac{w_i\left(1-w_i\right) }{3
   \left(4-w_i\right)}}{\bigg(\left(\frac{\left(1+\sqrt{1-w_i}\right)^2}{w_i}\right)^{K_i}\!\!-\!\!\left(\frac{\left(1-\sqrt{1-w_i}\right)^2}{w_i}\right
   )^{K_i}\bigg)^2}\nonumber \\
           &\bigg( 24(\bar{\mu}_{-i}-\mu_i)^2 + 6(A_i-B_i)^2-12(\bar{\mu}_{-i}-A_i)(\bar{\mu}_{-i}-B_i)\nonumber \\
   &
   \bigg( \left(\frac{(1+\sqrt{1-w_i})^2}{w_i}\right)^{K_i} - \left(\frac{(1-\sqrt{1-w_i})^2}{w_i}\right)^{K_i} \bigg) \bigg)\nonumber \\
   &+\frac{w_i^2(1-w_i)}{3(4-w_i)}\big( 3(\bar{\mu}_{-i}-\mu_i)^2 + \frac{1}{4}(A_i-B_i)^2 \big)\bigg\},
    \end{align}
 where $\bar{\mu}_{-i} = \sum_{j\ne i}w_j\mu_j/(1-w_i)$.
The system's MSE $L^*(\{K_i\}_{i=1}^N)$ in \eqref{Lm}
can be obtained according to {(2)} and Proposition~{3}. Note that $L^*(\{K_i\}_{i=1}^N)$ is separable in each $K_i$. We thus define its MSE $\bar{L}_i^*(K_i)$ from each labeler $i$ as follows:
\begin{align}\label{A-H-1}
    \bar{L}_i^*(K_i) =& \frac{w_i\left(1-w_i\right) }{3
   \left(4-w_i\right)   \left(\left(\frac{\left(1+\sqrt{1-w_i}\right)^2}{w_i}\right)^{K_i}-\left(\frac{\left(1-\sqrt{1-w_i}\right)^2}{w_i}\right
   )^{K_i}\right)^2}  \Bigg( 24\bigg(\frac{\sum_{j\ne i}w_j\mu_j}{1-w_i}-\mu_i\bigg)^2 + 6(A_i-B_i)^2 \nonumber \\
   &-12\bigg(\frac{\sum_{j\ne i}w_j\mu_j}{1-w_i}-A_i\bigg)
   \bigg(\frac{\sum_{j\ne i}w_j\mu_j}{1-w_i}-B_i\bigg)\bigg( \left(\frac{(1+\sqrt{1-w_i})^2}{w_i}\right)^{K_i} - \left(\frac{(1-\sqrt{1-w_i})^2}{w_i}\right)^{K_i} \bigg) \Bigg).
\end{align}
Note that we ignore the last term in \eqref{Lm} because it is independent of $K_i$.
In the following, we prove that  $L^*(\{K_i\}_{i=1}^N)$ decreases with each $K_i$ case by case.\looseness=-1

i) If $\frac{\sum_{j\ne i}w_j\mu_j}{1-w_i} \in [A_i, B_i]$, we have the numerator of $\bar{L}_i^*$ in \eqref{A-H-1} is always positive. Note that $\left(\frac{(1+\sqrt{1-w_i})^2}{w_i}\right)^{K_i} - \left(\frac{(1-\sqrt{1-w_i})^2}{w_i}\right)^{K_i} $ increases with $K_i$ due to $w_i \in (0, 1)$, $\frac{(1+\sqrt{1-w_i})^2}{w_i} \in (1, \infty)$ and $\frac{(1-\sqrt{1-w_i})^2}{w_i} \in (0, 1)$. Accordingly, we have $\bar{L}_i^*$ in \eqref{A-H-1} decreases with $K_i$ if $\frac{\sum_{j\ne i}w_j\mu_j}{1-w_i} \in [A_i, B_i]$.

ii) If $\frac{\sum_{j\ne i}w_j\mu_j}{1-w_i} \in (-\infty, A_i) \bigcup (B_i, \infty)$, the derivative of $\bar{L}_i^*$ in \eqref{A-H-1} is
\begin{align*}
    \frac{\partial \bar{L}_i^*}{\partial K_i} =& \frac{-12 w_i\left(1-w_i\right) \bigg(\frac{\sum_{j\ne i}w_j\mu_j}{1-w_i}-A_i\bigg)\bigg(\frac{\sum_{j\ne i}w_j\mu_j}{1-w_i}-B_i\bigg)}{3
   \left(4-w_i\right)   \left(\left(\frac{\left(1+\sqrt{1-w_i}\right)^2}{w_i}\right)^{K_i}-\left(\frac{\left(1-\sqrt{1-w_i}\right)^2}{w_i}\right
   )^{K_i}\right)^2}  \frac{\partial \bigg( \left(\frac{(1+\sqrt{1-w_i})^2}{w_i}\right)^{K_i} - \left(\frac{(1-\sqrt{1-w_i})^2}{w_i}\right)^{K_i} \bigg)}{\partial K_i} \\
    &+ \frac{w_i\left(1-w_i\right) }{3
   \left(4-w_i\right)}  \frac{\partial \frac{1}{\left(\left(\frac{\left(1+\sqrt{1-w_i}\right)^2}{w_i}\right)^{K_i}-\left(\frac{\left(1-\sqrt{1-w_i}\right)^2}{w_i}\right
   )^{K_i}\right)^2}}{\partial K_i} \Bigg( 24\bigg(\frac{\sum_{j\ne i}w_j\mu_j}{1-w_i}-\mu_i\bigg)^2 + 6(A_i-B_i)^2 \nonumber \\
   &-12\bigg(\frac{\sum_{j\ne i}w_j\mu_j}{1-w_i}-A_i\bigg)\bigg(\frac{\sum_{j\ne i}w_j\mu_j}{1-w_i}-B_i\bigg)\bigg( \left(\frac{(1+\sqrt{1-w_i})^2}{w_i}\right)^{K_i} - \left(\frac{(1-\sqrt{1-w_i})^2}{w_i}\right)^{K_i} \bigg) \Bigg).
\end{align*}
Note that the first term of the above $\frac{\partial \bar{L}_i^*}{\partial K_i}$ is negative due to $w_i \in (0, 1)$, $\frac{\sum_{j\ne i}w_j\mu_j}{1-w_i} \in (-\infty, A_i) \bigcup (B_i, \infty)$ and $\left(\frac{(1+\sqrt{1-w_i})^2}{w_i}\right)^{K_i} - \left(\frac{(1-\sqrt{1-w_i})^2}{w_i}\right)^{K_i} $ increasing in $K_i$. We can thus show $\frac{\partial \bar{L}_i^*}{\partial K_i} < 0$ by  showing its second term is negative. Since $\frac{\partial \frac{1}{\left(\left(\frac{\left(1+\sqrt{1-w_i}\right)^2}{w_i}\right)^{K_i}-\left(\frac{\left(1-\sqrt{1-w_i}\right)^2}{w_i}\right
   )^{K_i}\right)^2}}{\partial K_i} < 0$ due to $\left(\frac{(1+\sqrt{1-w_i})^2}{w_i}\right)^{K_i} - \left(\frac{(1-\sqrt{1-w_i})^2}{w_i}\right)^{K_i} $ increasing in $K_i$, we only need to show that 
\begin{align*}
    & \Bigg( 24\bigg(\frac{\sum_{j\ne i}w_j\mu_j}{1-w_i}-\mu_i\bigg)^2 + 6(A_i-B_i)^2-12\bigg(\frac{\sum_{j\ne i}w_j\mu_j}{1-w_i}-A_i\bigg)\nonumber \\
   &\bigg(\frac{\sum_{j\ne i}w_j\mu_j}{1-w_i}-B_i\bigg)\bigg( \left(\frac{(1+\sqrt{1-w_i})^2}{w_i}\right)^{K_i} - \left(\frac{(1-\sqrt{1-w_i})^2}{w_i}\right)^{K_i} \bigg) \Bigg) > 0,
\end{align*}
which is equivalent to
\begin{align}\label{H}
    \frac{B_i - \frac{\sum_{j\ne i}w_j\mu_j}{1-w_i}}{A_i - \frac{\sum_{j\ne i}w_j\mu_j}{1-w_i}} x^2 + \bigg( \bigg(\frac{B_i - \frac{\sum_{j\ne i}w_j\mu_j}{1-w_i}}{A_i - \frac{\sum_{j\ne i}w_j\mu_j}{1-w_i}}\bigg)^2+1 \bigg)x - \frac{B_i - \frac{\sum_{j\ne i}w_j\mu_j}{1-w_i}}{A_i - \frac{\sum_{j\ne i}w_j\mu_j}{1-w_i}} > 0,
\end{align}
where 
\begin{align*}
    x = \left(\frac{(1+\sqrt{1-w_i})^2}{w_i}\right)^{K_i} > 1, w_i \in (0, 1), K_i \geq 1.
\end{align*}
Note that the left-hand side of \eqref{H} increases with $x > 1$. Further, it is positive when $x=1$. Therefore, we have \eqref{H} holds for any $K_i \geq 1$, which implies $\bar{L}_i^*$ in \eqref{A-H-1} decreases with $K_i$ if $\frac{\sum_{j\ne i}w_j\mu_j}{1-w_i} \in (-\infty, A_i) \bigcup (B_i, \infty)$. 

In summary, we have $\bar{L}_i^*$ in \eqref{A-H-1} decreases with $K_i$ and $L^*$ in \eqref{Lm} thus decreases with each $K_i$.

The system's MSE $L^*$ in {(10)} can be obtained according to Corollary~\ref{co-2} and Proposition~{4}. If $w_i = \frac{1}{N}$ and $\sigma_i^2 = \sigma^2$ for $i \in [N]$, $L^*$ in {(10)} becomes
\begin{align*}
    L^*(N) = \frac{N-1}{(4N-1)N}\sigma^2,
\end{align*}
which decreases with $N \geq 2$ due to $\frac{\partial L^*(N)}{\partial N} < 0$. It is easy to see that $\lim_{N\to\infty} L^*(N) = 0$. We then finish the proof.\looseness=-1

\section{Proof of Proposition 5}\label{Ap-L}

Note that $\frac{1-w_i}{4-w_i}$ decreases with $w_i\in(0,1)$, which implies 
\begin{align*}
    \frac{1-w_i}{4-w_i} < \frac{1}{4}, w_i \in (0, 1).
\end{align*}
Therefore, we have $r_1$ in {(11)} as follows:
\begin{align*}
    r_1 &= \frac{\sum_{i=1}^N \frac{(1-w_i)}{4-w_i}w_i^2\sigma_i^2}{\sum_{i=1}^N w_i^2\sigma_i^2} < \frac{\sum_{i=1}^N \frac{1}{4}w_i^2\sigma_i^2}{\sum_{i=1}^N w_i^2\sigma_i^2} = \frac{1}{4}.
\end{align*}
If $\theta_i \in U[A, B]$ and $w_i = \frac{1}{N}$ for $i\in[N]$, $r_1$ in {(11)} becomes
\begin{align*}
    r_1(N) = \frac{N-1}{4N-1},
\end{align*}
which increases with $N$ due to $r_1'(N) > 0$. It is easy to see that $\lim_{N\to\infty} r_1(N) = \frac{1}{4}$.

\section{{Proof of Proposition~{6}}}\label{Ap-CBA}

{Under committed averaging, the system announces $\hat{\theta}=\frac{1}{N}\sum_{j=1}^N m_j$ with reports $m_j\in[0,1]$, and each labeler $i$ chooses $m_i$ to minimize his loss in {(1)}. Let $S_{-i}=\sum_{j\ne i}m_j(\theta_j)$, which is independent of $\theta_i$ and $m_i$. Expanding {(1)} gives
\begin{align*}
\ell_i=\mathbb{E}\Big(\theta_i-\frac{m_i+S_{-i}}{N}\Big)^2=\frac{1}{N^2}\Big(m_i-\big(N\theta_i-\mathbb{E}[S_{-i}]\big)\Big)^2+\frac{\mathrm{Var}(S_{-i})}{N^2},
\end{align*}
which is a strictly convex quadratic function of $m_i$. Hence, labeler $i$'s best response is the projection of its unconstrained minimizer onto $[0,1]$:
\begin{align*}
m_i(\theta_i)=\min\big\{1,\max\{0,\,N\theta_i-\mathbb{E}[S_{-i}]\}\big\}.
\end{align*}
In a symmetric Bayesian equilibrium, all labelers use the same strategy $m(\cdot)$ with $c=\mathbb{E}[m(\theta_j)]$, so that $\mathbb{E}[S_{-i}]=(N-1)c$ and $c$ solves the fixed-point equation
\begin{align*}
c=g(c):=\mathbb{E}\big[\min\{1,\max\{0,N\theta-(N-1)c\}\}\big],\quad \theta\sim U[0,1].
\end{align*}
Since $g'(c)=-(N-1)\Pr\big(0<N\theta-(N-1)c<1\big)\le 0$, the function $c-g(c)$ strictly increases in $c$, and the fixed point is unique. For $c=\frac{1}{2}$, the strategy $m(\theta)=\min\{1,\max\{0,N\theta-\frac{N-1}{2}\}\}$ satisfies $m(1-\theta)=1-m(\theta)$, which implies $\mathbb{E}[m(\theta)]=\frac{1}{2}=c$. Hence, the unique symmetric Bayesian equilibrium is the strategy given in the main text.

We next derive the system's alignment loss. As $\mathbb{E}[\theta_i-m(\theta_i)]=\frac{1}{2}-\frac{1}{2}=0$ and the terms are independent across labelers, {(2)} becomes
\begin{align*}
L_1^{e}=\mathbb{E}\Big(\frac{1}{N}\sum_{i=1}^N\big(\theta_i-m(\theta_i)\big)\Big)^2=\frac{1}{N}\,\mathbb{E}\big(\theta-m(\theta)\big)^2.
\end{align*}
Let $a=\frac{N-1}{2N}$ and $b=\frac{N+1}{2N}$. We have $\theta-m(\theta)=\theta$ for $\theta\in[0,a]$, $\theta-m(\theta)=(N-1)(\frac{1}{2}-\theta)$ for $\theta\in[a,b]$, and $\theta-m(\theta)=\theta-1$ for $\theta\in[b,1]$. By symmetry around $\frac{1}{2}$,
\begin{align*}
\mathbb{E}\big(\theta-m(\theta)\big)^2=2\int_0^{a}\theta^2d\theta+(N-1)^2\int_{a}^{b}\Big(\theta-\frac{1}{2}\Big)^2d\theta=\frac{2}{3}\Big(\frac{N-1}{2N}\Big)^3+\frac{2(N-1)^2}{3}\Big(\frac{1}{2N}\Big)^3=\frac{(N-1)^2}{12N^2}.
\end{align*}
Since $\sigma^2=\frac{1}{12}$ for $U[0,1]$, we obtain $L_1^{e}=\frac{(N-1)^2}{12N^3}=\frac{(N-1)^2}{N^3}\sigma^2$, which equals $\big(\frac{N-1}{N}\big)^2$ times benchmark~1's loss $L_1=\frac{\sigma^2}{N}$ in Lemma~{1}, as committed averaging retains more information than the prior mean.

Finally, by {(10)} with $w_i=\frac{1}{N}$, our PAID incurs $L^*=\frac{(N-1)\sigma^2}{(4N-1)N}$ as in Appendix~\ref{Ap-K}. Therefore,
\begin{align*}
r_1^{e}=\frac{L^*}{L_1^{e}}=\frac{(N-1)\sigma^2}{(4N-1)N}\cdot\frac{N^3}{(N-1)^2\sigma^2}=\frac{N^2}{(4N-1)(N-1)}.
\end{align*}
The derivative of $r_1^{e}$ in $N$ has the numerator $2N(4N^2-5N+1)-N^2(8N-5)=-N(5N-2)<0$, so $r_1^{e}$ strictly decreases in $N$ from $\frac{4}{7}$ at $N=2$ to $\lim_{N\to\infty}r_1^{e}=\frac{1}{4}$. We then finish the proof.

For $N=2$, the equilibrium reports reduce to $m(\theta)=\min\{1,\max\{0,2\theta-\frac{1}{2}\}\}$ with $L_1^{e}=\frac{1}{96}$ and $L^*=\frac{1}{168}$, giving $r_1^{e}=\frac{4}{7}$.}

\section{Proof of Proposition {{7}}}\label{Ap-M}

From {(10)}, if $w_i=\frac{1}{N}$ and $\sigma_i^2=\sigma^2$ for
$i\in[N]$, our PAID incurs $L^{*}(N)=\frac{(N-1)\,\sigma^2}{(4N-1)N}$
as in Appendix~\ref{Ap-K}. Dividing $L^{*}(N)$ by the two branches of $L_2$ in
Lemma~{3} directly gives {(12)}. For the odd
branch, $\frac{d}{dN}\frac{N+2}{4N-1}=\frac{-9}{(4N-1)^2}<0$. Hence, it
strictly decreases from its value $\frac{5}{11}$ at $N=3$ and tends to
$\frac{1}{4}$. For the even branch,
$\frac{d}{dN}\frac{N-1}{4N-1}=\frac{3}{(4N-1)^2}>0$. Hence, it strictly
increases from its value $\frac{1}{7}$ at $N=2$ and tends to
$\frac{1}{4}$. Hence $\frac{1}{7}\le r_2\le\frac{5}{11}$ for any
$N\ge 2$, with the maximum attained only at $N=3$ and the minimum only
at $N=2$. We then finish the proof.\looseness=-1

\section{Proof of Proposition {{8}}}\label{Ap-P}

Proposition~{8} can be proved by following the same steps as in the proof of Proposition~{1} in Appendix~\ref{Ap-E}.\looseness=-1

\section{Proof of Proposition {{9}}}\label{Ap-Q}

It is enough to prove that $\mathbb{E}_{\{\theta_i\}_{i=1}^N, \{n_i\}_{i=1}^N}[L^*]$ in $\Delta L^*$ in {(13)} has an order of $O(D^2)$ to prove that $\Delta L^*$ has such an order, since the second term in $\Delta L^*$ is independent of $D$. Suppose that $\theta_i \in U[\hat{A}_i, \hat{B}_i]$ and $A_i+D \in [\theta_{i, M}, \theta_{i, M+1}]$, where $\hat{A}_i \in [A_i-D, A_i+D]$, $M \leq \lfloor K_i/2\rfloor$ and $\theta_{i, M}$ is given in Proposition~{8}. Accordingly, we have
\begin{align*}
    &\mathbb{E}_{\{\theta_i\}_{i=1}^N, \{n_i\}_{i=1}^N}[L^*] \\  =&\sum_{i=1}^N\Bigg(\sum_{m=0}^{M-1}\int_{\hat{A}_i=\theta_{i,m}}^{\theta_{i,m+1}} \frac{1}{2D(A_i+B_i-2\hat{A}_i)} \bigg( 
 \sum_{k=m}^{K_i-m-2}\frac{2}{3}\bigg(\frac{\theta_{i,k+1}-\theta_{i,k}}{2}\bigg)^3+\frac{2}{3}\bigg(\frac{\theta_{i,m}+\theta_{i,m+1}}{2}-\hat{\theta}_i\bigg)^3\bigg) d\hat{\theta}_i \\
 &\ \ \ \ \ \ \ \ \ \ + \int_{\hat{A}_i=\theta_{i,M}}^{A_i+D} \frac{1}{2D(A_i+B_i-2\hat{A}_i)} \bigg( 
 \sum_{k=M}^{K_i-M-2}\frac{2}{3}\bigg(\frac{\theta_{i,k+1}-\theta_{i,k}}{2}\bigg)^3+\frac{2}{3}\bigg(\frac{\theta_{i,M}+\theta_{i,M+1}}{2}-\hat{\theta}_i\bigg)^3\bigg) d\hat{\theta}_i \Bigg) \\
<&\sum_{i=1}^N\Bigg(\sum_{m=0}^{M-1}\int_{\hat{A}_i=\theta_{i,m}}^{\theta_{i,m+1}} \frac{1}{2D(A_i+B_i-2(A_i+D))} \bigg( 
 \sum_{k=m}^{K_i-m-2}\frac{2}{3}\bigg(\frac{\theta_{i,k+1}-\theta_{i,k}}{2}\bigg)^3 +\frac{2}{3}\bigg(\frac{\theta_{i,m}+\theta_{i,m+1}}{2}-\hat{\theta}_i\bigg)^3\bigg) d\hat{\theta}_i \\
 &\ \ \ \ \ \ \ \ \ \ + \int_{\hat{A}_i=\theta_{i,M}}^{A_i+D} \frac{1}{2D(A_i+B_i-2(A_i+D))} \bigg( 
 \sum_{k=M}^{K_i-M-2}\frac{2}{3}\bigg(\frac{\theta_{i,k+1}-\theta_{i,k}}{2}\bigg)^3 +\frac{2}{3}\bigg(\frac{\theta_{i,M}+\theta_{i,M+1}}{2}-\hat{\theta}_i\bigg)^3\bigg) d\hat{\theta}_i \Bigg) \\
 &= \frac{1}{2D(A_i+B_i-2(A_i+D))}\Bigg(\sum_{m=0}^{M-1}\sum_{k=m}^{K_i-m-2}\frac{2}{3} \bigg(\frac{\theta_{i,k+1}-\theta_{i,k}}{2}\bigg)^3 (\theta_{i,m+1}-\theta_{i,m}) \\
 &+ \sum_{k=M}^{K_i-M-2} \frac{2}{3}\bigg(\frac{\theta_{i,k+1}-\theta_{i,k}}{2}\bigg)^3(A_i+D-\theta_{i,M}) - \frac{1}{6} \bigg( \bigg( \frac{\theta_{i,M}+\theta_{i, M+1}}{2}-(A_i+D) \bigg)^4 
- \bigg(\frac{\theta_{i,M}+\theta_{i, M+1}}{2}\bigg)^4\bigg) \Bigg).
\end{align*}
According to \eqref{tht}, we have each $\theta_{i,k}$ is linear in $D$ under uniform distribution and identical mean $\mu_i=\mu$. 
Besides, the numerator of the above $\mathbb{E}_{\{\theta_i\}_{i=1}^N, \{n_i\}_{i=1}^N}[L^*]$ has the order of $O(D^4)$ and the denominator has the order of $D^2$, which implies that  $\mathbb{E}_{\{\theta_i\}_{i=1}^N, \{n_i\}_{i=1}^N}[L^*]$ incurs a complexity order of $O(D^2)$. $\Delta L^*$ in {(13)} thus has an order of $O(D^2)$.

\section{{Proof of Proposition~{10}}}\label{Ap-MAL}

{Let $\hat{\theta}_i^{t}=\hat{\theta}_i(m_i^*(\theta_i))$ in {(6)} denote labeler $i$'s decoded preference under truthful feedback, and let $a_i=\hat{\theta}_i(k_i)$ denote the decoded preference of the arbitrary index $k_i\in\bar{M}_i$ fed back by labeler $i\in\mathcal{M}$. The system then determines $\hat{\theta}_{mal}=\sum_{i\notin\mathcal{M}}w_i\hat{\theta}_i^{t}+\sum_{i\in\mathcal{M}}w_ia_i$, and its aggregation error decomposes as
\begin{align*}
\sum_{i=1}^N w_i\theta_i-\hat{\theta}_{mal}=e^*+d,\quad e^*=\sum_{i=1}^N w_i\big(\theta_i-\hat{\theta}_i^{t}\big),\quad d=\sum_{i\in\mathcal{M}}w_i\big(\hat{\theta}_i^{t}-a_i\big),
\end{align*}
where $\mathbb{E}[(e^*)^2]=L^*$ is our PAID's alignment loss under truthful feedback. Each decoded preference is the conditional mean of a sub-interval of $[A_i,B_i]$ and thus lies in $[A_i,B_i]$, which implies $|d|\le\sum_{i\in\mathcal{M}}w_i(B_i-A_i)$. By Minkowski's inequality,
\begin{align*}
\sqrt{L_{mal}}=\sqrt{\mathbb{E}\big(e^*+d\big)^2}\le\sqrt{\mathbb{E}[(e^*)^2]}+\sqrt{\mathbb{E}[d^2]}\le\sqrt{L^*}+\sum_{i\in\mathcal{M}}w_i(B_i-A_i),
\end{align*}
which proves the first bound.

For $\theta_i\sim U[0,1]$ and $w_i=\frac{1}{N}$ with $|\mathcal{M}|=m$, let $\mu=\frac{1}{2}$ and decompose the error alternatively as $u+v$ with
\begin{align*}
u=\frac{1}{N}\sum_{i\notin\mathcal{M}}\big(\theta_i-\hat{\theta}_i^{t}\big)+\frac{1}{N}\sum_{i\in\mathcal{M}}(\theta_i-\mu),\quad v=\frac{1}{N}\sum_{i\in\mathcal{M}}(\mu-a_i).
\end{align*}
The summands of $u$ are independent across labelers with zero mean, since $\hat{\theta}_i^{t}$ is the conditional mean of $\theta_i$ on its sub-interval. Hence,
\begin{align*}
\mathbb{E}[u^2]=\frac{1}{N^2}\sum_{i\notin\mathcal{M}}\mathbb{E}\big(\theta_i-\hat{\theta}_i^{t}\big)^2+\frac{m\sigma^2}{N^2}\le L^*+\frac{m}{12N^2},
\end{align*}
where the inequality uses $L^*=\frac{1}{N^2}\sum_{i=1}^N\mathbb{E}(\theta_i-\hat{\theta}_i^{t})^2$ and $\sigma^2=\frac{1}{12}$. To bound $v$, note that the others' weighted mean is $\sum_{j\ne i}w_j\mu_j=\frac{1-w_i}{2}$, so {(7)} at $k=1$ with $\theta_{i,0}=0$ gives $\theta_{i,1}=\frac{w_i\theta_{i,2}+2(1-w_i)}{2(2-w_i)}$. As $\theta_{i,2}\ge\theta_{i,1}$, we have $\theta_{i,1}\ge\frac{2(1-w_i)}{4-3w_i}\ge\frac{2}{5}$ for $w_i=\frac{1}{N}\le\frac{1}{2}$. As {(7)} is invariant under $\theta\mapsto1-\theta$, the boundaries are symmetric around $\frac{1}{2}$ and $\theta_{i,K_i-1}=1-\theta_{i,1}\le\frac{3}{5}$. Hence, every decoded preference lies in $[\frac{\theta_{i,1}}{2},1-\frac{\theta_{i,1}}{2}]\subseteq[\frac{1}{5},\frac{4}{5}]$, so $|\mu-a_i|\le\frac{3}{10}<\frac{1}{3}$ and $|v|\le\frac{m}{3N}$. By Minkowski's inequality again,
\begin{align*}
\sqrt{L_{mal}}\le\sqrt{\mathbb{E}[u^2]}+\sqrt{\mathbb{E}[v^2]}\le\sqrt{L^*+\frac{m}{12N^2}}+\frac{m}{3N}.
\end{align*}
Finally, $L^*=\frac{N-1}{12N(4N-1)}\to0$, $\frac{m}{12N^2}\to0$, and $\frac{m}{3N}\to0$ as $N\to\infty$ when $m=o(N)$, so $L_{mal}$ vanishes. We then finish the proof.

}
\end{document}